\documentclass[11pt]{article}

\usepackage[letterpaper,margin=1in]{geometry}
\usepackage[T1]{fontenc}
\usepackage[utf8]{inputenc}
\usepackage{times}
\usepackage{microtype}

\usepackage{amsmath,amssymb,amsfonts}

\usepackage{graphicx}
\usepackage{float}
\usepackage{wrapfig}
\usepackage{booktabs}
\usepackage{caption}
\usepackage{subcaption}
\usepackage{algorithm}
\usepackage{algpseudocode}

\usepackage[dvipsnames]{xcolor}
\usepackage{enumitem}
\setlist[itemize]{leftmargin=1.5em,itemsep=2pt,topsep=4pt}
\usepackage{newunicodechar}
\newunicodechar{↳}{\ensuremath{\hookrightarrow}}

\usepackage[round,authoryear]{natbib}
\usepackage{url}
\usepackage[colorlinks=true,
            linkcolor=MidnightBlue,
            citecolor=MidnightBlue,
            urlcolor=MidnightBlue]{hyperref}

\usepackage{authblk}

\title{\Large\bfseries Hybrid ACNs: Unifying Auto-Compressing \\ and Residual Architectures}

\author[1]{Vaggelis Dorovatas}
\author[1]{Alexandros Potamianos}
\affil[1]{National Technical University of Athens\\
\texttt{vdorovatas@hotmail.gr}, \texttt{potam@central.ntua.gr}}

\date{}

\begin{document}

\maketitle

\begin{abstract}
We propose \textbf{Hybrid Auto-Compressing Networks (H-ACNs)}, unifying ACNs and ResNets under a single mathematical formulation controlled by trainable scalar residual weighting parameters per layer. Through theoretical analysis, we show that both architectures represent points on a continuous spectrum, with traditional ACNs and ResNets as special cases. Our key contribution is demonstrating that H-ACNs, when initialized close to ACNs, match ResNets training efficiency while preserving ACN-like robustness and compression capabilities. Experiments across vision transformers, MLP-mixers, and GPT-2 architectures show that H-ACNs achieve training convergence on par with ResNets, while maintaining ACNs superior noise robustness and generalization. Furthermore, we discover that learned residual weights exhibit distinct connectivity patterns across tasks, namely, vision tasks favor local connectivity patterns resembling early visual cortex processing, while language tasks converge to modular hierarchical inter-layer structures similar to hierarchical language processing regions. We also examine how initialization impacts performance and connectivity, challenging the universality of the common ResNet-like initialization of residual weights. Overall, our results establish Hybrid ACNs as a practical framework for efficiently balancing training speed and representation quality, while revealing principles of how functional connectivity patterns should vary across domains, modalities, and tasks.
\end{abstract}

\begin{figure}[H]
    \centering
    \vspace{-0.5em}
    \begin{subfigure}[b]{\textwidth}
        \centering
        \includegraphics[width=0.25\textwidth]{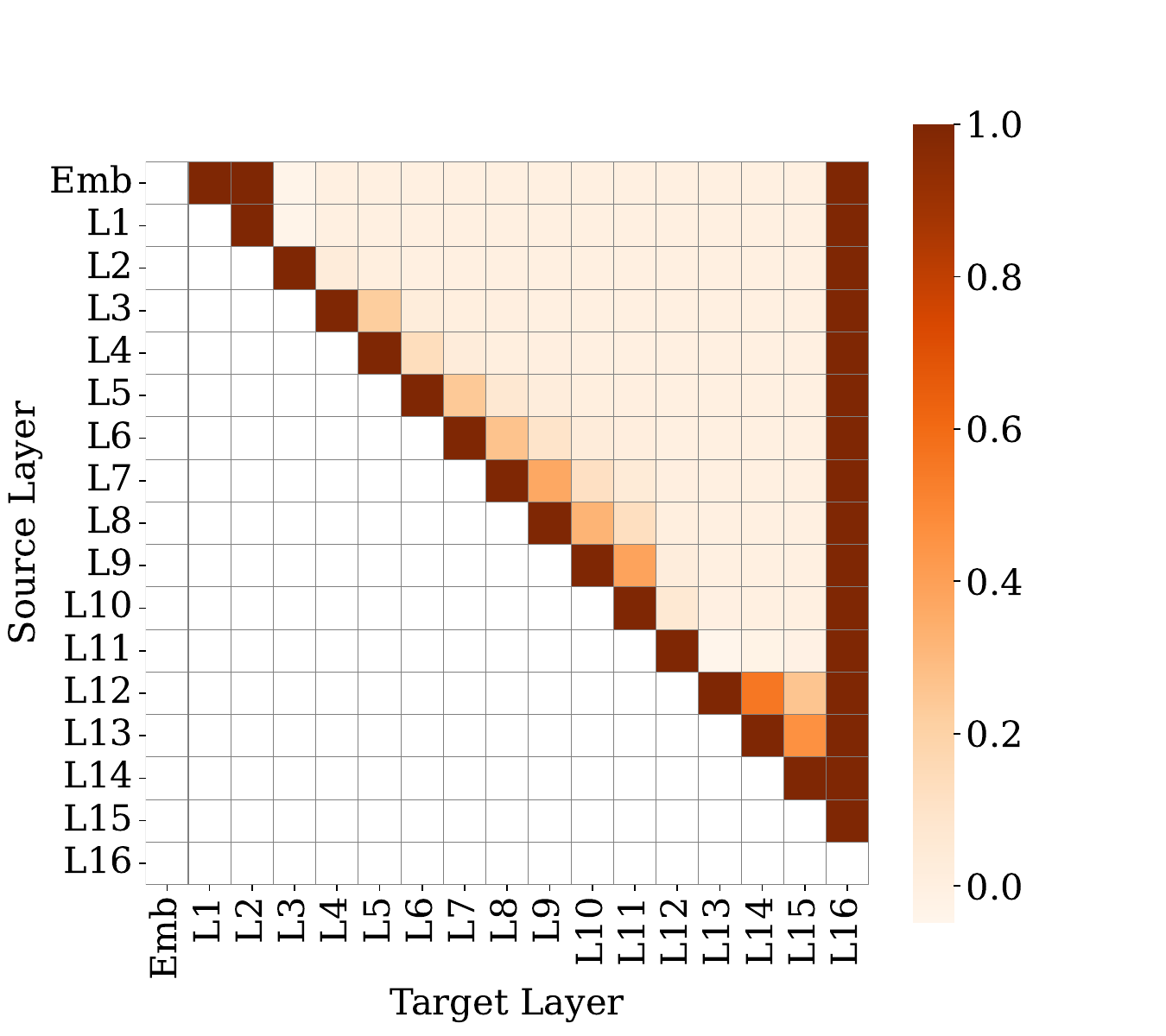}\hspace{1.5em}%
        \includegraphics[width=0.25\textwidth]{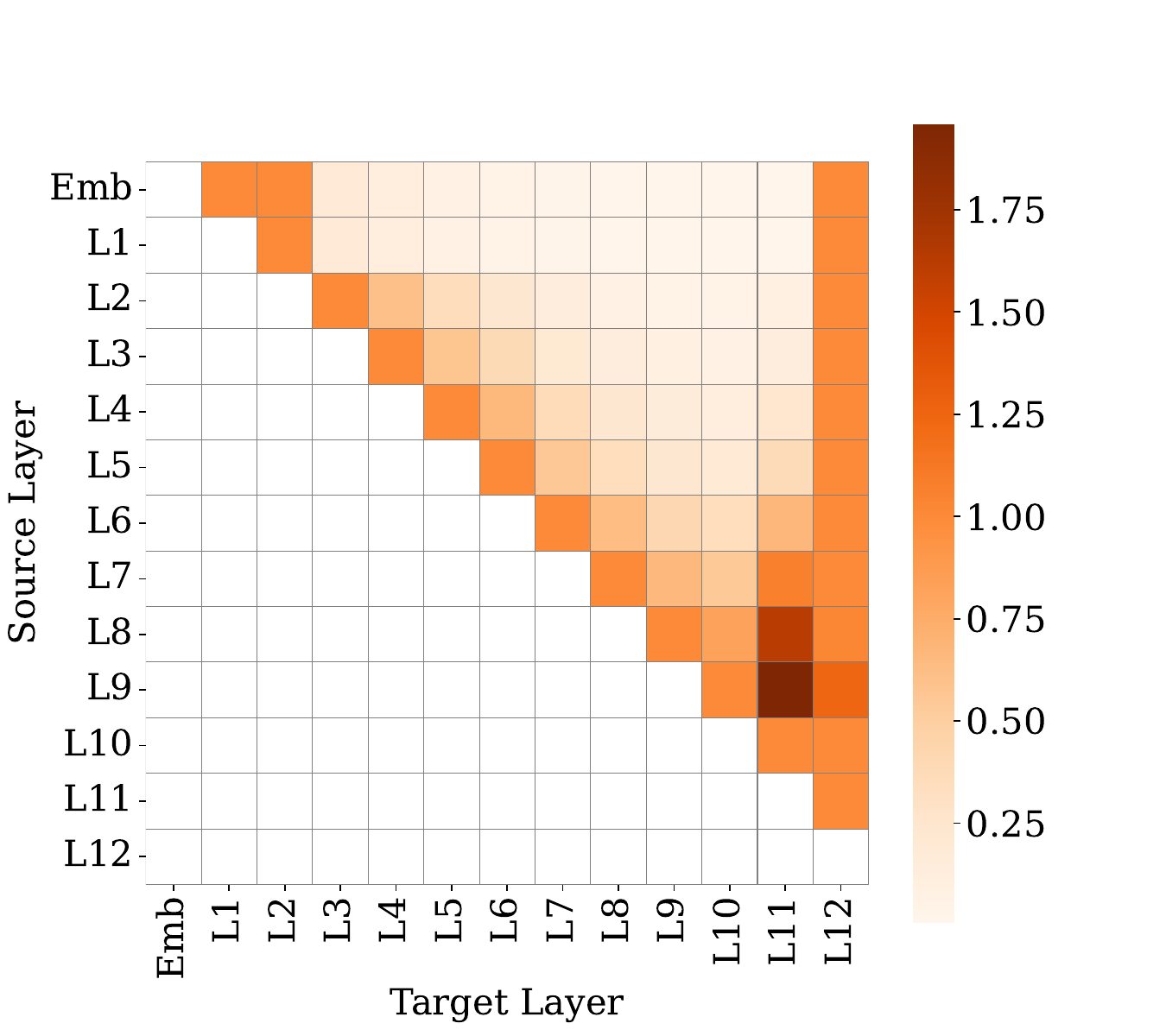}
        \caption{\textbf{Learned inter-layer connectivity in \textit{vision} classification models}}
        \label{fig:row1}
    \end{subfigure}

    \vspace{0.3em}

    \begin{subfigure}[b]{\textwidth}
        \centering
        \includegraphics[width=0.25\textwidth]{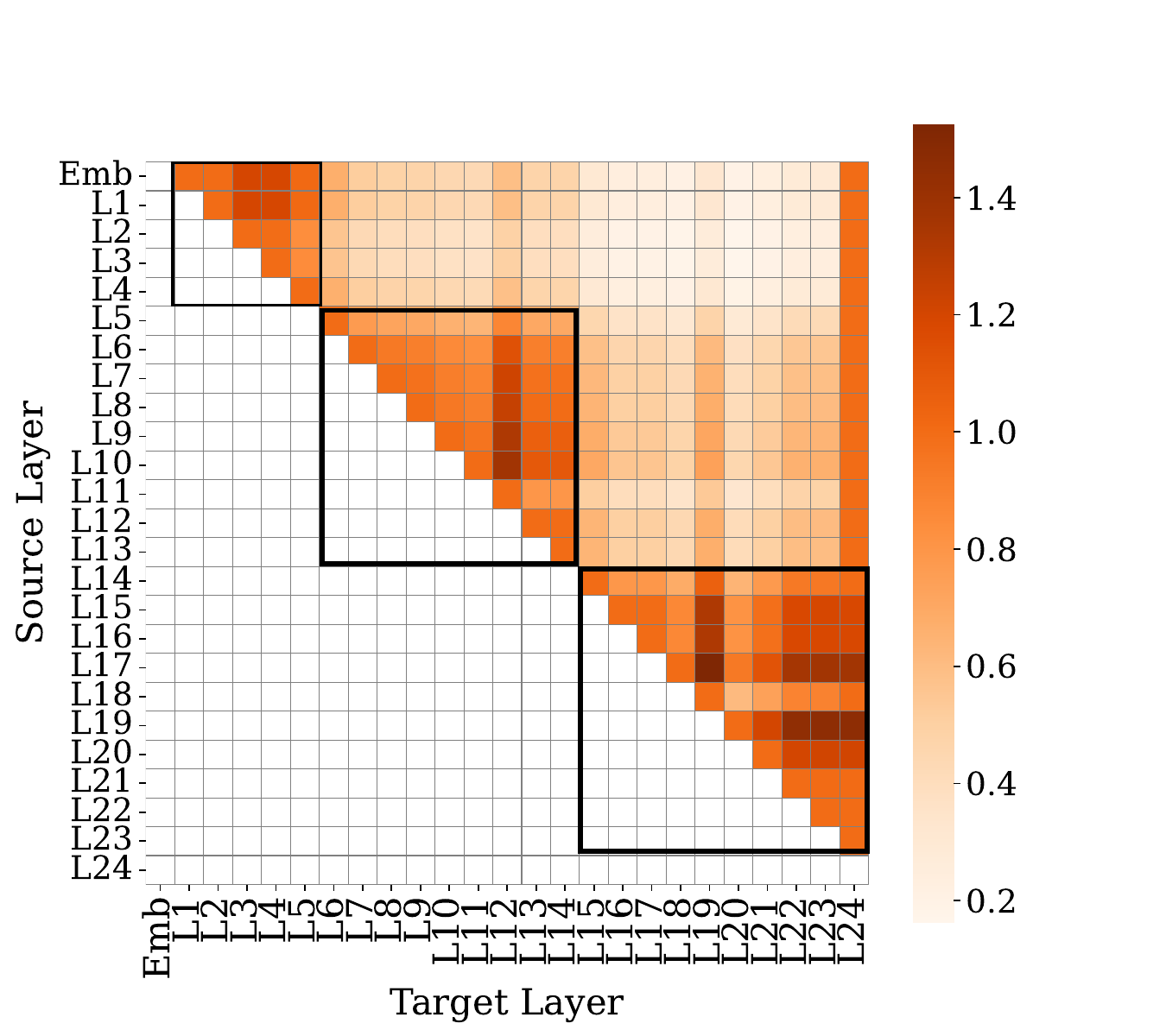}\hspace{1.5em}%
        \includegraphics[width=0.25\textwidth]{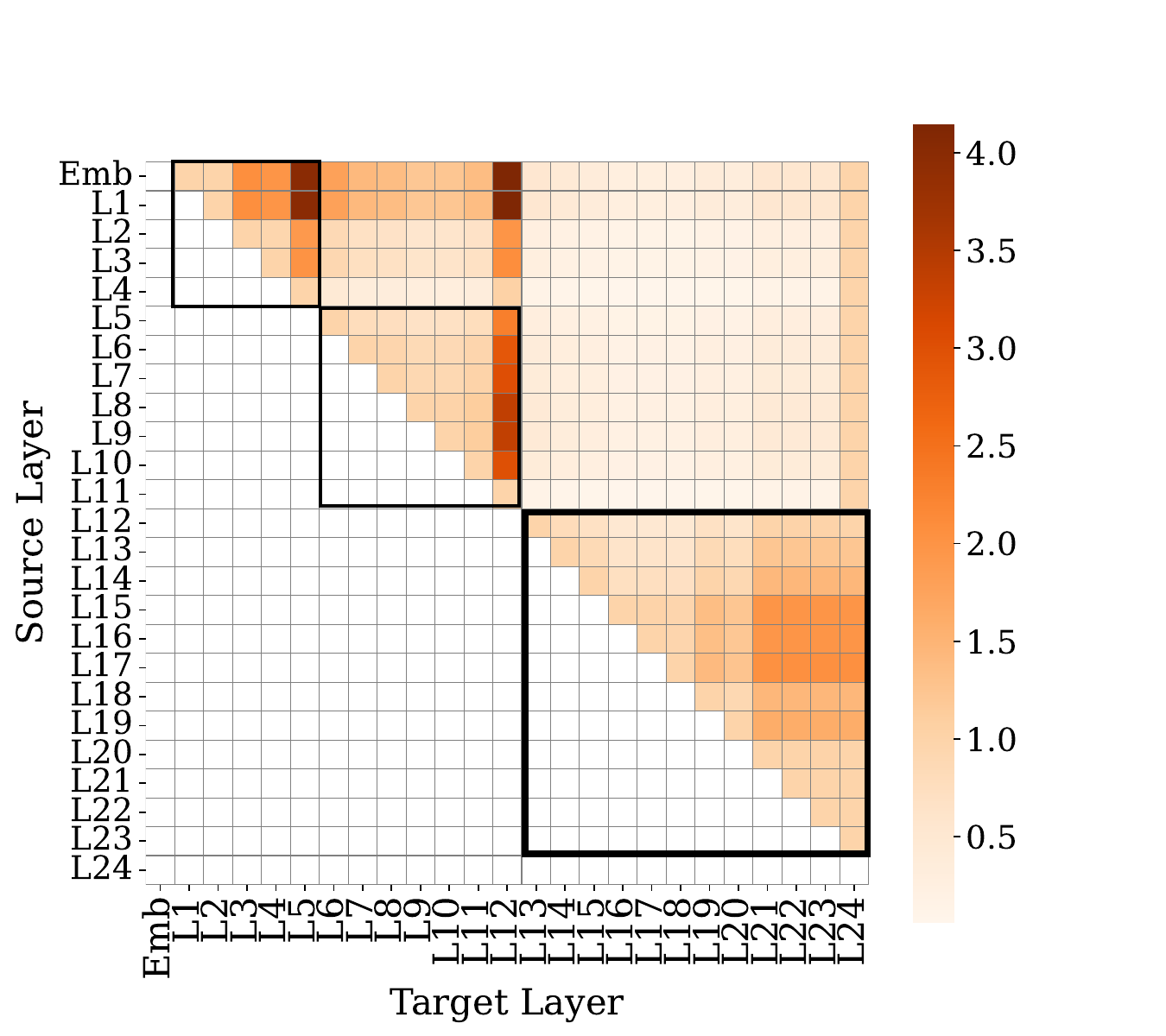}
        \caption{\textbf{Learned inter-layer connectivity in \textit{language} models}}
        \label{fig:row2}
    \end{subfigure}
    \caption{Entry $C[i][j]$ (Sec.~\ref{section:hybrid_acns}): direct connection strength from source layer $i$ to target layer $j$.}
    \label{fig:teaser}
\end{figure}

\section{Introduction}

Deep neural networks face a fundamental tradeoff between learning robust, generalizable representations and achieving efficient, stable training \citep{279181, balduzzi2017shattered, zhang2024residual}. While architectures that enhance robustness~\citep{yang2020interpolation} or promote rich feature learning, e.g., via dense connectivity, often produce superior representations and better generalization \citep{huang2017densely}, they typically suffer from training instabilities, slower convergence, or computational overhead \citep{srivastava2015highway, yang2020interpolation}. Conversely, architectures optimized for training efficiency, such as residual networks, enable rapid convergence and stable gradient flow \citep{he2016deep} but may underutilize network depth and produce less robust representations \citep{zhang2024residual, lad2024remarkable, csordas2025language, yang2020interpolation}. This tradeoff between representation quality and training efficiency remains a central challenge in neural architecture design.

Recently, Auto-Compressing Networks~\citep{dorovatas2025auto} (ACNs) have been introduced, replacing residual connections with direct long feedforward connections from each layer to the output. Unlike traditional feedforward or residual architectures, ACNs enable automatic compression during training; networks naturally learn to concentrate critical information in early layers while deeper layers become redundant for simpler tasks, all without external pruning or regularization. Further, ACNs achieve better representational quality through enhanced noise robustness, superior generalization in low-data regimes, and improved continual learning capabilities \citep{dorovatas2025auto}. However, this architectural design comes at a significant cost: ACNs suffer from substantially slower training convergence and reduced training stability compared to their residual counterparts, making them less practical for large-scale applications despite their representational advantages.

This raises a fundamental research question: can we create a unified architecture that smoothly interpolates between ACNs and ResNets, capturing the compression capabilities and representational advantages of ACNs while maintaining the training stability and efficiency of residual networks? Furthermore, if we allow such a hybrid architecture to learn its own connectivity patterns through trainable interpolation parameters, what architectural structures emerge across different domains and tasks? Do vision and language tasks converge to fundamentally different connectivity patterns, and what do these learned structures reveal about the functional connectivity requirements of different cognitive tasks? And also, how does the initialization in the connectivity space---that is, the connectivity inductive biases---shape their behavior? These questions build on recent work exploring learnable dense connectivity, including depth-weighted averaging in transformers \citep{pagliardini2024denseformer}, attention-based layer fusion methods \citep{elnokrashy2022depth} and neural architecture search approaches that learn optimal residual connections through trainable weights \citep{pham2018efficient, wang2023drf}, and connect this direction with the auto-compression property~\citep{dorovatas2025auto}.

To address these questions we propose Hybrid Auto-Compressing Networks (H-ACNs), which unify ACNs and ResNets under a single mathematical formulation controlled by trainable scalar residual weighting parameters per layer. Through theoretical analysis, we demonstrate that both architectures represent points on a continuous spectrum, with traditional ACNs and ResNets as special cases. Our main contributions are:

\begin{itemize}
    \item \textbf{H-ACNs achieve ResNet-like training efficiency while preserving ACN-like robustness, compression capabilities, and superior generalization} across vision transformers, MLP-mixers, and GPT-2 architectures. This translates into better downstream performance for complex tasks.

    \item \textbf{Learned residual weights exhibit distinct connectivity patterns across tasks and modalities}: vision tasks converge to local connectivity patterns resembling early visual cortex processing, while language tasks develop modular hierarchical inter-layer structures similar to hierarchical language processing regions, as shown in Fig.~\ref{fig:teaser}.

    \item We find that initialization encodes powerful architectural priors that determine the final structure and behavior of the network, making the starting point as critical as the search algorithm itself. From this perspective, \textbf{one of our key contributions is the integration of learnable architectures with the auto-compressing inductive bias at initialization}.
\end{itemize}

\section{Hybrid ACNs: Interpolating between ACNs and ResNets}
\label{section:hybrid_acns}

ACNs and ResNets represent two instances of multi-path architectures, with distinct inter-layer connectivity patterns but a common output summation formula $y$:
\begin{equation}
\label{eq:long_connections}
  x_{i}^{ACN} = f_{i}(x_{i-1}^{ACN}), \qquad
  x_{i}^{Res} = f_{i}(x_{i-1}^{Res}) + x_{i-1}^{Res}, \qquad
  y = x_0 + \sum_{i=1}^{L} f_{i}(x_{i-1}).
\end{equation}

In ResNets, the final sum $y$ is implicit, arising from the residual accumulation at each layer, as each layer adds its output to the residual stream. A closer look at their equations indicates that they can be unified under a single mathematical formulation, controlled by a scalar residual weighting parameter for each layer, forming \textbf{Hybrid-ACNs} (H-ACNs):
\begin{equation}
\label{eq:hacn}
  x_{i}^{H\!ACN} = f_{i}(x_{i-1}^{H\!ACN}) + a_i x_{i-1}^{H\!ACN}, \qquad
  y^{H\!ACN} = x_0 + \sum_{i=1}^{L} f_{i}(x_{i-1}^{H\!ACN}).
\end{equation}
Specifically, setting $a_i=0$, $\forall i$, corresponds to a vanilla ACN, while $a_i=1$, $\forall i$, recovers a vanilla ResNet.\footnote{In Appendix~\ref{appendix:algo}, we provide a pseudo-implementation of the H-ACN forward pass, unifying ResNets and ACNs forward passes, for additional clarity.} Intermediate values of $a_i$ produce architectures that interpolate between the two, resulting in distinct connectivity patterns determined by the residual weights. By making these weights trainable, the network can dynamically learn its \textbf{inter-layer connectivity} during training.

Across architectures, the \textbf{input to layer $\mathbf{k}$} as a function of the outputs of previous layers can be expressed as:
\begin{equation}
\label{eq:input}
    \mathrm{input}_k = \sum_{i=0}^{k-1} c_{i \to k} \, h_i,
\end{equation}
where $h_i = f_i(x_{i-1}), \forall i>0$, is the output of layer $i$, $h_0$ denotes the input embedding and $c_{i \to k}$ denotes the \textbf{strength of the direct residual connection from layer $i$ (source) to layer $k$ (target)} (e.g., via shortcut or residual pathways). We can then calculate $c_{i \to j}$ for all layers and store them in the \textbf{Direct Layer Connectivity Matrix}, a square matrix $C \in \mathbb{R}^{(L+1) \times (L+1)}$, where $L$ is the number of layers and $C[i][j] = c_{i \to j}$. Therefore, in this structure, \textbf{column $k$} of $C$ corresponds to the vector $\mathbf{c}^k = [c_{0 \to k}, c_{1 \to k}, \dots, c_{(k-1) \to k}, 0, \dots, 0]$, which stores all weights of Eq.~\ref{eq:input}. By default, $c_{(k-1) \to k} = 1$ as successive layers are always connected by the direct feed-forward connections in all considered architectures. Under this definition, it holds that:
\begin{itemize}
    \item in standard FFNs each layer $j$ receives input only from layer $j-1$, resulting in $C[j-1][j] = 1$ and all other entries zero (Fig.~\ref{fig:ffn}),
    \item in standard residual architectures, $C[i][j] = 1, \forall i<j$ (Fig.~\ref{fig:res}),
    \item for ACNs, we have $C[j-1][j] = 1$ and $C[i][L] = 1, \forall i<L$; the rest being zero (Fig.~\ref{fig:acn}).
\end{itemize}

For H-ACNs, in order to avoid $O(L^2)$ residual weight parameter growth and the $O(L)$ additional memory required during the forward pass (to store the outputs of all layers independently), we introduce $L$ learnable residual weights. These weights act synergistically, enabling direct inter-layer connections through multiplicative interactions:
\begin{equation}
\label{eq:alpha}
    c_{i \to j} = \prod_{l=i+1}^{j-1} a_l .
\end{equation}
To further illustrate how this equation is derived, we revisit Eq.~\ref{eq:hacn} and expand, as an example, the input of layer~4 as a function of the outputs of all preceding layers:
\begin{equation}
x_4 = h_3 + a_3x_3 = h_3 + a_3 (h_2 + a_2 x_2) = \dots =
\underbrace{1}_{c_{3 \to 4}}h_3
+ \underbrace{a_3}_{c_{2 \to 4}}h_2
+ \underbrace{a_3 a_2}_{c_{1 \to 4}}h_1
+ \underbrace{a_3 a_2 a_1}_{c_{0 \to 4}}h_0,
\end{equation}
where $x_i$ and $h_i$ are the input and output of layer~$i$, respectively, and $h_0$ the initial input embedding.

As discussed previously, ACNs and ResNets represent two extreme points of multi-path network architectures in terms of the paths available within the network. Following the analysis of~\citet{veit2016residual} and as argued in the original ACN paper, ACNs have a number of paths that grows linearly with the number of layers, whereas residual networks exhibit an exponential growth in paths. H-ACNs interpolate between these two extremes and can behave more like residual or auto-compressing architectures depending on the structure of the matrix $C$ determined by the learned residual weights. These weights act as gates, modulating signal flow: for small to medium $a$ values, forward signals naturally attenuate, preserving the layer-wise characteristics of ACNs. For more complex tasks, the residual gates can open (more), allowing strong information flow to deeper layers and improving training and gradient propagation.

Importantly, this gate tuning and the resulting information flow dynamics are learned internally by the network during optimization, since the residual weights are trainable. Training such learnable architectures constitutes a dynamic system that converges to different behaviors depending on initialization. As we hypothesize and validate empirically, different initializations of the $\alpha$ parameters---i.e., imposing either an auto-compressing or residual inductive bias---lead to distinct dynamics, final behaviors, and connectivity patterns.

\section{Experiments}

In this section, we implement and test the proposed H-ACN architecture in a variety of tasks, modalities and architectures, ranging from image classification (CIFAR-10~\citep{Krizhevsky2009LearningML}, ImageNet~\citep{russakovsky2014imagenet}) to language modeling (OpenWebText2~\citep{gao2020pile}, PG-19~\citep{rae2019compressive}). We consider MLP-Mixer~\citep{tolstikhin2021mlp} and Transformer~\citep{vaswani2017attention, dosovitskiy2020image} models and compare H-ACNs against vanilla Residual and vanilla ACN architectures.\footnote{In Appendix~\ref{appendix:related} we further compare H-ACNs with other recent residual architectures.} This section is organized as follows: Subsection~\ref{subsec:mixer} covers MLP-Mixer on CIFAR-10, Subsection~\ref{subsec:vit} discusses ViT on ImageNet, and Subsection~\ref{subsec:gpt2} details GPT-2 pre-training.

\subsection{Experimental Setup}

\paragraph{Layer-wise accuracy.} This metric is our primary tool for evaluating the performance of intermediate layers and auto-compression, following~\citet{dorovatas2025auto}. Layer-wise accuracy for layer $i$ refers to the accuracy obtained by performing a forward pass up to layer $i$, treating it as if it were the final layer and feeding it into a common head trained on the full network.

\paragraph{Initialization of residual weights.} Across all experiments, we initialize the residual weights from the normal distribution $\mathcal{N}(0.25, 0.005)$. This initialization places the network close to a vanilla ACN, effectively imposing the auto-compressing inductive bias. In Appendix~\ref{appendix:ablation} we ablate other choices involving depth-wise initialization, while in Section~\ref{sec:emergence_of_structure} we further explore the behavior under different mean values. We note that, in this work, we focus on investigating the behavior and performance of the learnable architecture when it is initialized closer to an ACN vs.\ a ResNet. More complex initialization schemes (e.g., layer-dependent) or alternative training strategies of the residual weighting are left for future work.\footnote{Another technique we employ to enhance the forward pass of H-ACNs and ACNs is \textit{Depth-Adaptive LayerNorm}; further details and an ablation study of its effect are provided in Appendix~\ref{appendix:ablation}.}

\subsection{Bridging Auto-Compression and Task Learning}
\label{subsec:mixer}

We begin by integrating the three architectures into a 16-layer MLP-Mixer and training on the CIFAR-10 classification dataset for 300 epochs. Additional training details and hyperparameter settings are provided in Appendix~\ref{appendix:training_details}. In Figure~\ref{fig:layer_wise_acc_c10}, we show the layer-wise accuracy of the three variants. We observe that \textbf{H-ACNs achieve performance comparable to the residual architecture \textit{at the same training steps}, while simultaneously exhibiting auto-compression behavior similar to ACNs}. Furthermore, in Figure~\ref{fig:c10_loss}, which presents the training loss over epochs, we find that H-ACNs demonstrate a significant advantage over ACNs in training speed, outperforming even the residual architectures. Notably, ACNs require approximately 100 additional epochs to match the performance of H-ACNs and Residuals. Overall, H-ACNs effectively combine the strengths of both architectures, bridging the gap between auto-compression and efficient learning.

\begin{figure}[t]
    \centering
    \begin{subfigure}[b]{0.33\textwidth}
        \centering
        \includegraphics[width=\textwidth]{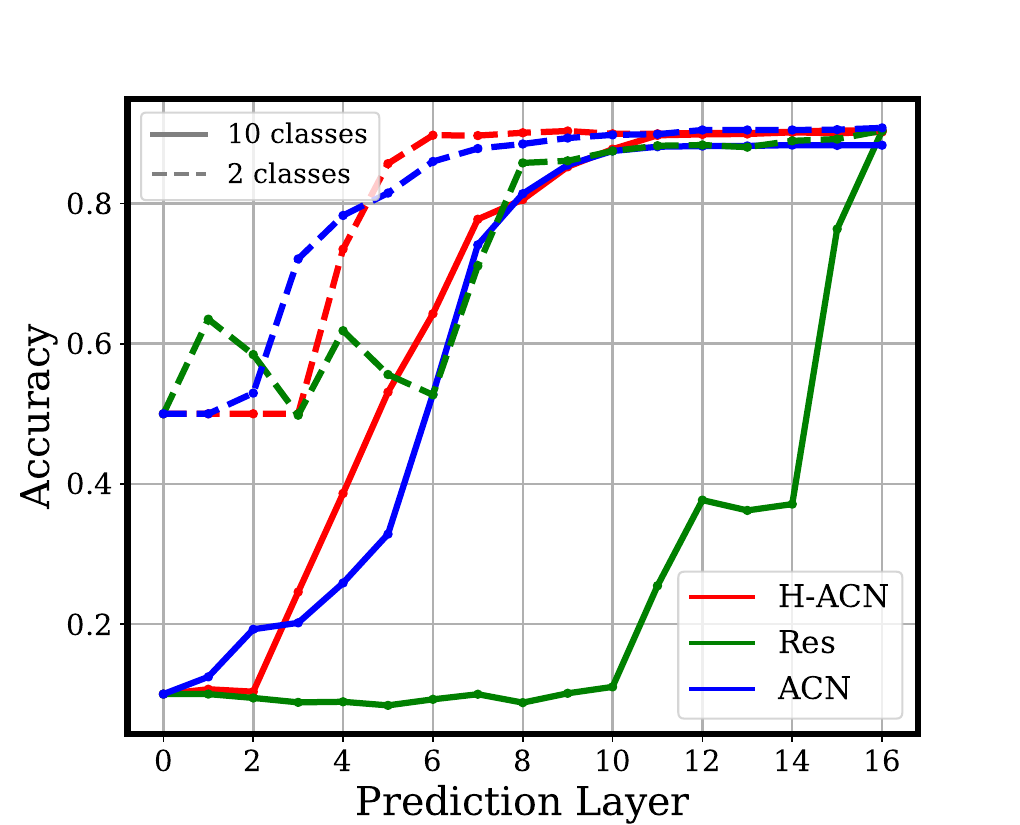}
        \caption{Layer-wise accuracy.}
        \label{fig:layer_wise_acc_c10}
    \end{subfigure}\hfill
    \begin{subfigure}[b]{0.32\textwidth}
        \centering
        \includegraphics[width=\textwidth]{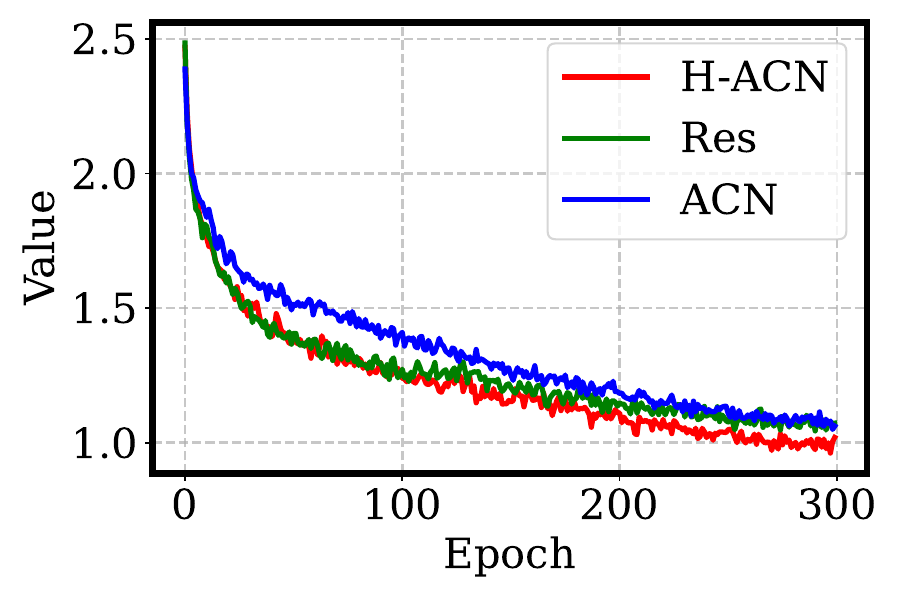}
        \caption{Training loss (C-10).}
        \label{fig:c10_loss}
    \end{subfigure}\hfill
    \begin{subfigure}[b]{0.32\textwidth}
        \centering
        \includegraphics[width=\textwidth]{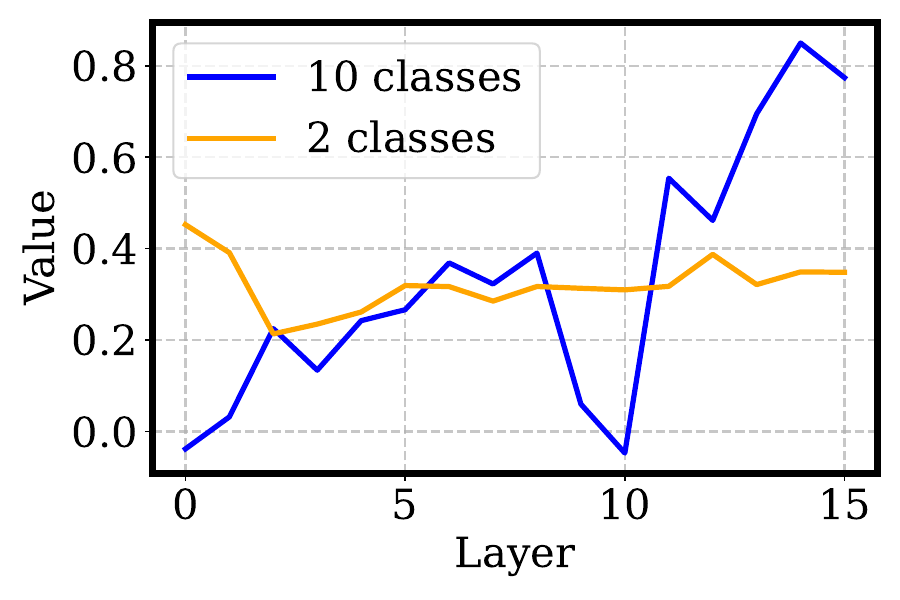}
        \caption{Converged residual weights.}
        \label{fig:c10_alphas}
    \end{subfigure}
    \caption{\textbf{MLP-Mixer on CIFAR-10.}}
    \label{fig:mixer_c10}
\end{figure}

\subsubsection{Converged Connectivity vs.\ Task Difficulty}

As shown by~\citet{dorovatas2025auto}, auto-compression is a function of task difficulty, measured there as the number of classes in a classification task. Here, we replicate this experiment to examine the behavior and converged connectivity of the H-ACN model as task difficulty varies. Intuitively, we expect that as task difficulty decreases, (1) the auto-compression of H-ACNs will increase, similar to the behavior observed in ACNs, and (2) the converged connectivity of H-ACNs will more closely resemble that of ACNs in the connectivity space, with $\alpha$ values (residual weights) being smaller, effectively revealing redundancy in the predefined architecture.

To validate this intuition, we modify the experiment by reducing the number of CIFAR-10 classes from 10 to 2 and training until the models achieve comparable performance to the 10-class case for a fair comparison. As shown in Figure~\ref{fig:layer_wise_acc_c10} (dashed lines), we confirm that for the two-class setting, the auto-compression of H-ACNs increases, mirroring ACN behavior. Interestingly, H-ACNs seem to achieve stronger auto-compression in this case, further highlighting the advantages of learnable architectures. Furthermore, Figure~\ref{fig:c10_alphas} shows that the converged residual weights have smaller magnitudes in the binary classification case, indicating that this task needs less capacity compared to the 10-class case. Another perspective, which we will also analyze later, is that \textit{as task difficulty increases, the intra-connectivity of the network also increases}.\footnote{The magnitudes of the residual weights determine the inter-layer connectivity; for a more detailed analysis we refer to Sec.~\ref{sec:emergence_of_structure}.} In summary, we observe a smooth interplay between ACNs and residual networks, with task difficulty acting as a key factor influencing the balance between these architectures in the learned connectivity of H-ACNs.

\subsection{Hybrid-AC Vision Transformers are Compact and Robust Classifiers}
\label{subsec:vit}

\begin{figure}[t]
    \centering
    \begin{subfigure}[b]{0.34\textwidth}
        \centering
        \includegraphics[width=\textwidth]{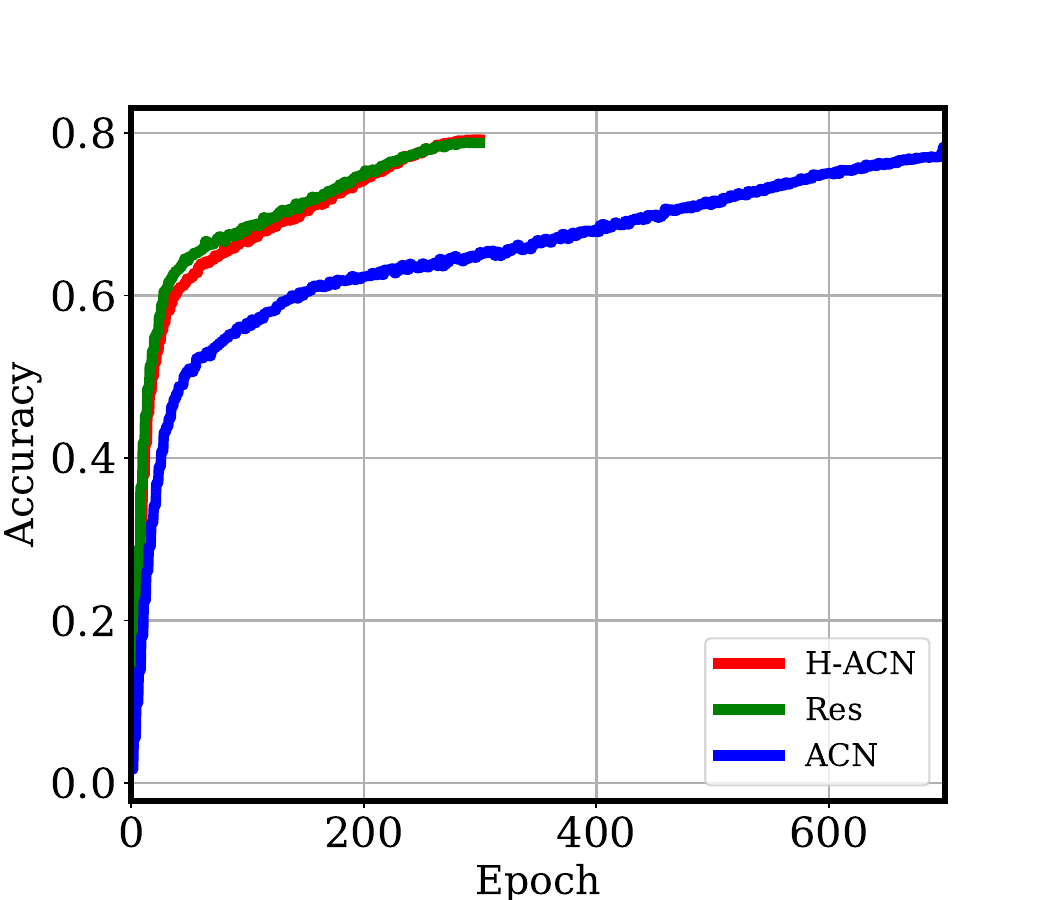}
        \caption{Accuracy vs.\ epochs.}
        \label{fig:imagenet_acc_vs_epochs}
    \end{subfigure}\hfill
    \begin{subfigure}[b]{0.22\textwidth}
        \centering
        \small
        \setlength{\tabcolsep}{5pt}
        \renewcommand{\arraystretch}{1.3}
        \begin{tabular}{lc}
            \toprule
            Model & Acc. \\
            \midrule
            Res   & 78.77 \\
            ACN   & 78.69 \\
            H-ACN & \textbf{79.20} \\
            \bottomrule
        \end{tabular}
        \vspace{1.5em}
        \caption{Best final accuracy.}
        \label{fig:imagenet_top_final_acc}
    \end{subfigure}\hfill
    \begin{subfigure}[b]{0.38\textwidth}
        \centering
        \small
        \setlength{\tabcolsep}{4pt}
        \renewcommand{\arraystretch}{1.3}
        \begin{tabular}{lcc}
            \toprule
            Noise & Res & H-ACN \\
            \midrule
            0   & 78.77 & \textbf{79.20} \\
            0.1 & $76.57 \pm 0.03$ & $\mathbf{77.02 \pm 0.05}$ \\
            0.3 & $66.89 \pm 0.03$ & $\mathbf{67.59 \pm 0.04}$ \\
            \bottomrule
        \end{tabular}
        \vspace{1.5em}
        \caption{Accuracy under \textbf{input zero-mean Gaussian noise}.}
        \label{fig:table_models}
    \end{subfigure}
    \caption{\textbf{ViT on ImageNet.}}
    \label{fig:vit_imagenet}
\end{figure}

Next, we consider more challenging tasks and larger architectures, specifically the Vision Transformer~\citep{dosovitskiy2020image} on the ImageNet-1k~\citep{russakovsky2014imagenet} classification dataset. We integrate the three architectures into a 12-layer ViT and train for 300 epochs, following the setup described by~\citet{beyer2022better}. We report the final top-1 accuracy (Figure~\ref{fig:imagenet_top_final_acc}) to evaluate the generalization capabilities of the architectures, and plot accuracy versus epochs (Figure~\ref{fig:imagenet_acc_vs_epochs}) to analyze their training dynamics.

From the accuracy vs.\ epochs plot we observe that H-ACNs match the training speed of residual networks, being trained significantly faster than ACNs (which require approximately 700 epochs to match the performance of their counterparts). Interestingly, we find that H-ACNs achieve the best top-1 final accuracy, outperforming both ACNs and ResNets. Results highlight the effectiveness as well as efficiency of interpolating between the two vanilla architectures.

\paragraph{Robustness against input noise.} One of the arguments for ACNs learning better and more robust representations is that they have been shown to be more resilient to input noise compared to residual networks. Here, we examine the behavior of H-ACNs under Gaussian input noise of zero mean and varying standard deviation (Figure~\ref{fig:table_models}). Across all noise levels, we find that H-ACNs consistently outperform residual networks, providing further evidence that H-ACNs successfully combine the advantages of both architectures. To summarize this ViT/ImageNet experiment: \textbf{H-ACNs achieved training speeds comparable to residual networks while showing stronger generalization and improved noise robustness, akin to ACNs}.

\subsection{Causal Language Modeling with Hybrid-AC Decoders}
\label{subsec:gpt2}

Finally, we explore the effect of inter-layer connectivity patterns in auto-regressive language modeling. Specifically, we want to examine how each architecture (Res, ACN, H-ACN) affects the training dynamics and the downstream zero-shot performance of language decoders.

\paragraph{Models.} We consider GPT-2~\citep{radford2019language} style decoder models with $L=24$ layers ($\sim$210M params), RoPE~\citep{su2024roformer} positional embeddings, maximum sequence length of 256 and embedding dimension $d=768$. All experimental details can be found in Appendix~\ref{appendix:training_details}.

\paragraph{Datasets.} For auto-regressive pre-training, we primarily use the OpenWebText2 dataset~\citep{gao2020pile} (OWT-2), which consists of around 17B tokens. We also pre-train on PG-19, consisting of full-length books published over 100 years ago and extracted from Project Gutenberg~\citep{rae2019compressive}. We use both datasets to investigate the learned connectivity patterns of H-ACNs as a function of the nature of the pre-training data, contrasting the literary and dated content of PG-19 with the more factual, diverse and contemporary web-based content of OpenWebText2.

For zero-shot evaluation of the pre-trained models, we consider popular downstream benchmarks, namely HellaSwag~\citep{zellers2019hellaswag} (commonsense inference with grounded scenarios), PIQA~\citep{bisk2020piqa} (physical reasoning about everyday situations), and ARC-E~\citep{clark2018think} (grade-school level multiple-choice questions testing scientific and logical reasoning).

\paragraph{Implementation details.} We consider residual and Hybrid ACN architectures.\footnote{We found that for the same training steps ACNs significantly underperform ResNets and H-ACNs, and thus we do not include them in the results.} All models are trained for 240K steps with a batch size of 128, totaling approximately 30B tokens seen during training. We use the AdamW~\citep{loshchilov2017decoupled} optimizer with cosine learning rate scheduling and warmup; detailed training hyperparameters are provided in Appendix~\ref{appendix:training_details}.

\begin{figure}[t]
    \centering
    \begin{subfigure}[b]{0.32\textwidth}
        \centering
        \includegraphics[width=\textwidth]{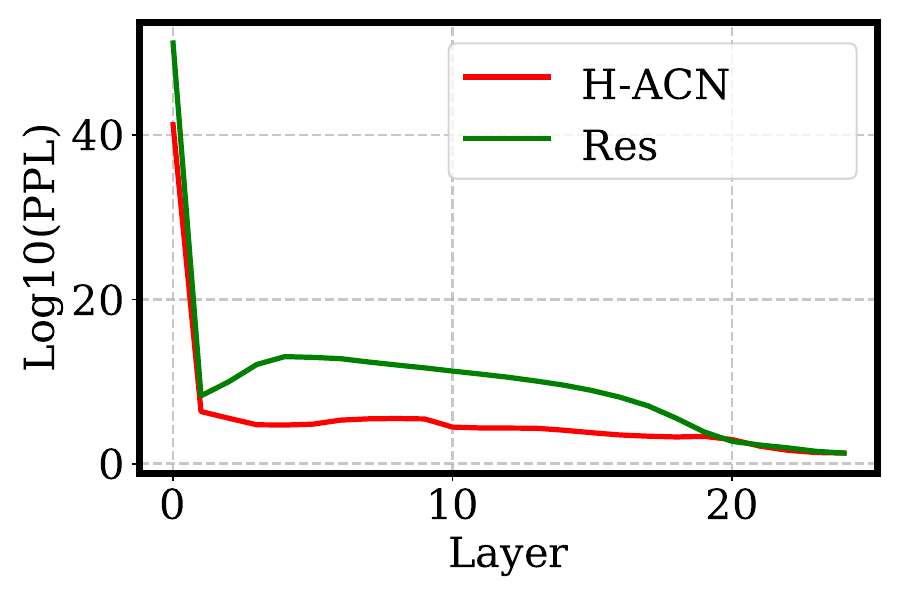}
        \caption{OWT-2 validation.}
        \label{fig:owt2}
    \end{subfigure}\hfill
    \begin{subfigure}[b]{0.32\textwidth}
        \centering
        \includegraphics[width=\textwidth]{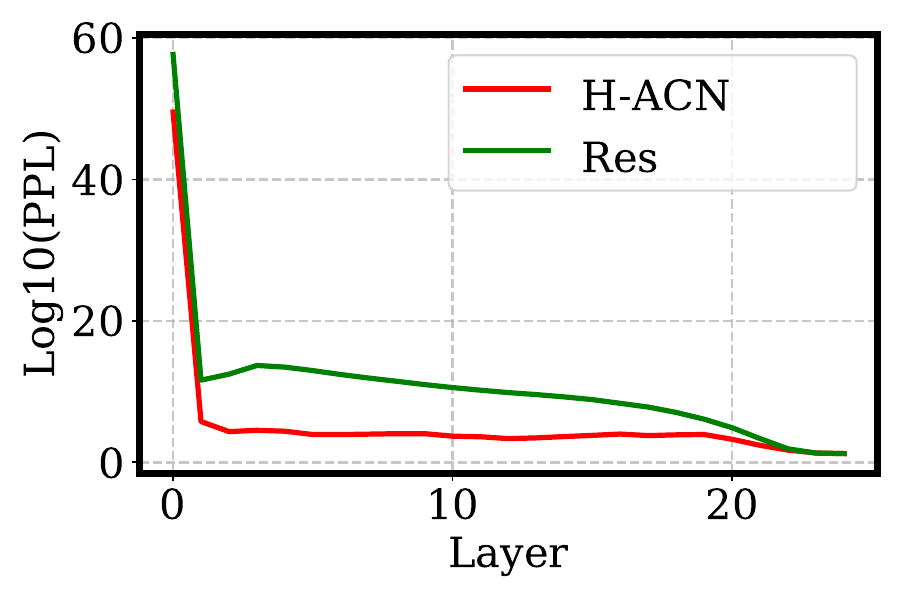}
        \caption{PG-19 validation.}
        \label{fig:pg19}
    \end{subfigure}\hfill
    \begin{subfigure}[b]{0.32\textwidth}
        \centering
        \small
        \setlength{\tabcolsep}{5pt}
        \renewcommand{\arraystretch}{1.2}
        \begin{tabular}{lcc}
            \toprule
            Dataset & Res & H-ACN \\
            \midrule
            HellaSwag & \textbf{29.16} & 29.12 \\
            PIQA      & 57.94 & \textbf{58.71} \\
            ARC-e     & 36.49 & \textbf{37.54} \\
            \midrule
            Avg.      & 41.2 & \textbf{41.8} \\
            \bottomrule
        \end{tabular}
        \vspace{1.5em}
        \caption{Zero-shot accuracy.}
        \label{tab:zero_shot}
    \end{subfigure}
    \caption{\textbf{GPT-2 models ($L=24$).} \textbf{(a, b)} Final validation perplexity (log scale, for visualization purposes) of all intermediate layers of the two models on (a) OpenWebText-2 (OWT-2) and (b) PG-19. \textbf{(c)} Zero-shot performance of the two models on various downstream datasets, when pre-trained on OWT-2.}
    \label{fig:lm}
\end{figure}

\paragraph{Results.} Figures~\ref{fig:owt2} and~\ref{fig:pg19} show the layer-wise validation perplexity\footnote{Computed in the same way as layer-wise accuracy.} of Residual and Hybrid ACN models in log scale.\footnote{We do this for visualization clarity; in the early and intermediate layers, Res PPL values are very large compared to H-ACN.} We see that in both cases, H-ACN performance is on par with the ResNet but with significantly improved intermediate layer perplexity.\footnote{Top-1 validation perplexity for H-ACN vs.\ Residual is $19.78$ vs.\ $19.82$ on OWT-2 and $16.78$ vs.\ $16.65$ on PG-19.} Then, we evaluate the pre-trained models' zero-shot downstream capabilities to assess how well they generalize. For this, we choose the models pre-trained on OWT-2, since it is modern and factual, thus closer to the nature of the downstream tasks.\footnote{We also tested PG-19 pre-trained models and observed poor zero-shot performance.} In Figure~\ref{tab:zero_shot}, we observe that H-ACNs show improved average downstream performance of $41.8\%$ compared to $41.2\%$ of the vanilla residuals, further \textbf{highlighting the stronger generalization capabilities of H-ACNs}.

\paragraph{Robustness against input character-level noise.} We test the robustness of the models pre-trained on OWT-2 against character-level noise on HellaSwag. For each character, with probability $p$, we either remove it, insert another character, or swap it with the subsequent character. We find (Table~\ref{tab:hellaswag_noise}) that H-ACNs again outperform residual networks under noisy conditions, \textbf{further extending the previously observed noise-robustness characteristics of auto-compressing architectures to the language domain}.

\begin{table}[t]
\centering
\small
\setlength{\tabcolsep}{8pt}
\renewcommand{\arraystretch}{1.15}
\begin{tabular}{lcc}
\toprule
\textbf{Noise ($p$)} & \textbf{Res} & \textbf{H-ACN} \\
\midrule
0 (w/o noise) & $\mathbf{29.16}$ & $29.12$ \\
0.01          & $27.55 \pm 0.15$ & $\mathbf{27.95 \pm 0.20}$ \\
0.03          & $26.10 \pm 0.22$ & $\mathbf{27.00 \pm 0.18}$ \\
\bottomrule
\end{tabular}
\caption{\textbf{GPT-2 ($L=24$).} Performance on HellaSwag under different character-level (insert/delete/swap) noise levels.}
\label{tab:hellaswag_noise}
\end{table}

\section{The Emergence of Structure: Analysis of the Residual Weights}
\label{sec:emergence_of_structure}

Having demonstrated that H-ACNs achieve training efficiency comparable to ResNets while learning superior representations with enhanced robustness and task-adaptive compression, we now examine the learned inter-layer connectivity structures that underlie these properties. This section analyzes how connectivity patterns are shaped by residual weight initialization, task complexity, data modality, and training dynamics.

To quantify these connectivity patterns, we define the \textbf{total connectivity strength} $\Gamma$ as $\|\boldsymbol{\alpha}\|_2/\sqrt{L}$, where $\boldsymbol{\alpha}$ represents the vector of learned residual weights and $L$ is the number of layers. This normalized magnitude serves as a scalar proxy for the overall strength of direct inter-layer connectivity, taking values $\Gamma=0$ for ACNs and $\Gamma=1$ for ResNets. Additionally, we analyze the full connectivity structure through the Direct Layer Connectivity Matrix $\mathbf{C} \in \mathbb{R}^{(L+1) \times (L+1)}$, where $\mathbf{C}[i][j] \equiv c_{i \rightarrow j}$ represents the connection strength from source layer $i$ to target layer $j$.

\begin{figure}[t]
    \centering
    \begin{minipage}[b]{0.48\textwidth}
        \centering
        \includegraphics[width=\linewidth]{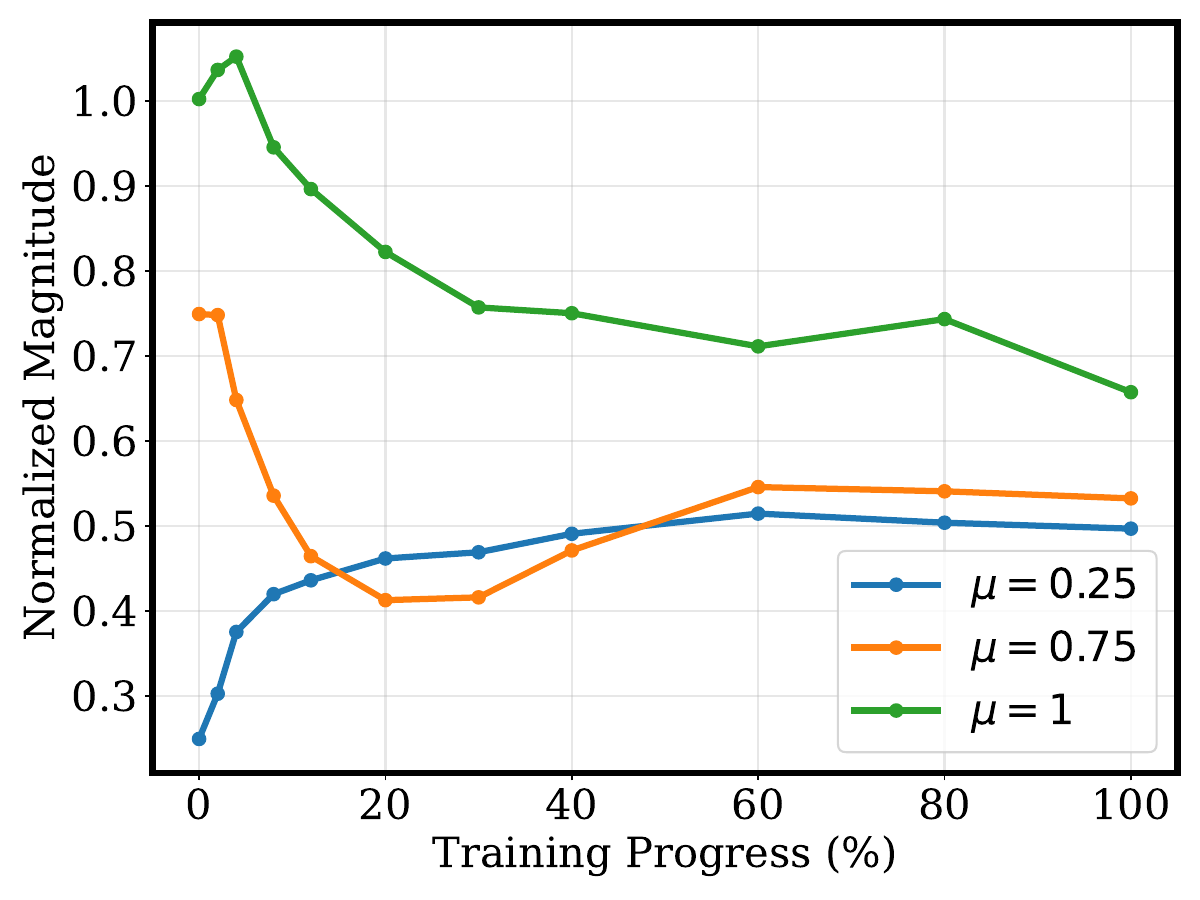}
        \captionof{figure}{\textbf{MLP-Mixer/CIFAR-10.} Evolution of total connectivity strength $\Gamma$ under different initializations $\alpha_i \sim \mathcal{N}(\mu, 0.005)$.}
        \label{fig:c10_init_total_strength_evol}
    \end{minipage}\hfill
    \begin{minipage}[b]{0.46\textwidth}
        \centering
        \small
        \setlength{\tabcolsep}{6pt}
        \renewcommand{\arraystretch}{1.2}
        \begin{tabular}{lc}
            \toprule
            Init of $\alpha$ & Acc. \\
            \midrule
            $\mu=0.25$ & $\mathbf{90.2}$ \\
            $\mu=0.75$ & $89.7$ \\
            $\mu=1$    & $88.7$ \\
            \bottomrule
        \end{tabular}
        \captionof{table}{\textbf{MLP-Mixer/CIFAR-10.} Best final accuracy under different initializations $\alpha_i \sim \mathcal{N}(\mu, 0.005)$.}
        \label{tab:c10_inits_acc}

        \vspace{1.2em}

        \begin{tabular}{lc}
            \toprule
            Dataset & $\Gamma$ \\
            \midrule
            CIFAR-2  & 0.326 \\
            CIFAR-10 & 0.428 \\
            ImageNet & 0.930 \\
            \bottomrule
        \end{tabular}
        \captionof{table}{\textbf{Total connectivity strength} $\Gamma$ for increasingly complex image tasks.}
        \label{tab:res_mag}
    \end{minipage}
\end{figure}

\paragraph{Residual weights initialization.}
The main H-ACN parameter is the mean $\mu$ of the distribution that initializes the residual weights $\alpha_i \sim \mathcal{N}(\mu, 0.005)$, controlling the interpolation between the ACN ($\mu = 0$) and ResNet ($\mu = 1$) regimes. Throughout our experiments, we initialize with $\mu = 0.25$, placing H-ACNs closer to the ACN regime. To understand how this choice affects performance, we test larger values of $\mu$ on the Mixer/CIFAR-10 setup. As shown in Table~\ref{tab:c10_inits_acc}, performance consistently deteriorates for larger values of $\mu$. Examining the evolution of total connectivity strength $\Gamma$ in Fig.~\ref{fig:c10_init_total_strength_evol} shows that ResNet-like initializations lead to more densely interconnected networks throughout training. Importantly, starting from a sparser connectivity pattern appears to yield better performance, suggesting that the network favors evolving from sparse to dense connectivity during training.\footnote{This experiment validates our choice of initialization values and suggests that architectural priors encoded in the initialization act as inductive biases shaping final network connectivity.}

\paragraph{Robustness of initialization.} To evaluate the robustness of our connectivity initialization, we compute the Pearson correlation of the converged residual weights across independent training runs. On GPT-2/OWT-2, we observe an average correlation of $95\%$, while on MLP-Mixer/CIFAR-10 we obtain $92\%$, suggesting that our initialization scheme consistently guides training toward stable connectivity solutions.

\begin{figure}[t]
    \centering
    \begin{subfigure}[b]{0.48\textwidth}
        \centering
        \includegraphics[width=\linewidth]{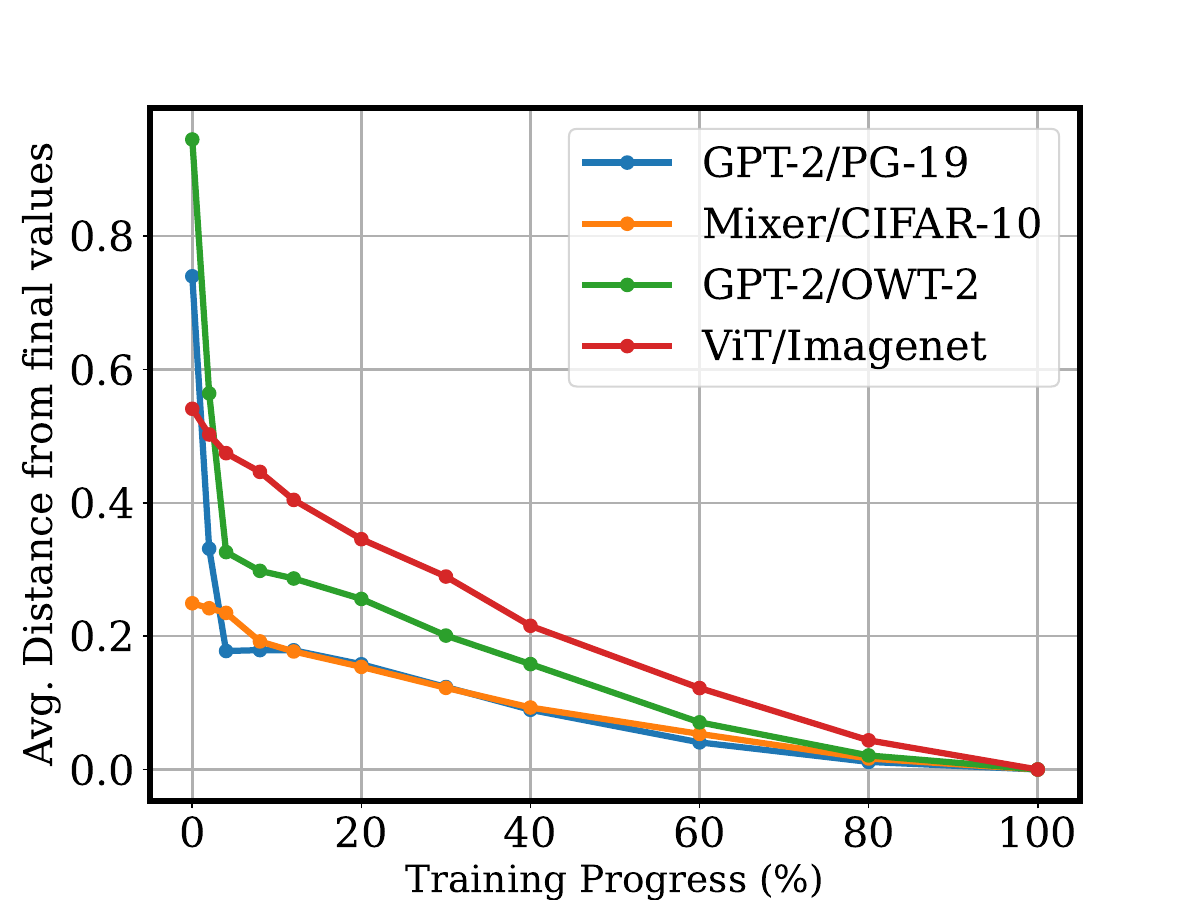}
        \caption{Convergence distance $\Delta_t$ of residual weights $\boldsymbol{\alpha}$.}
        \label{fig:avg_distance_from_final_values}
    \end{subfigure}\hfill
    \begin{subfigure}[b]{0.46\textwidth}
        \centering
        \includegraphics[width=\linewidth]{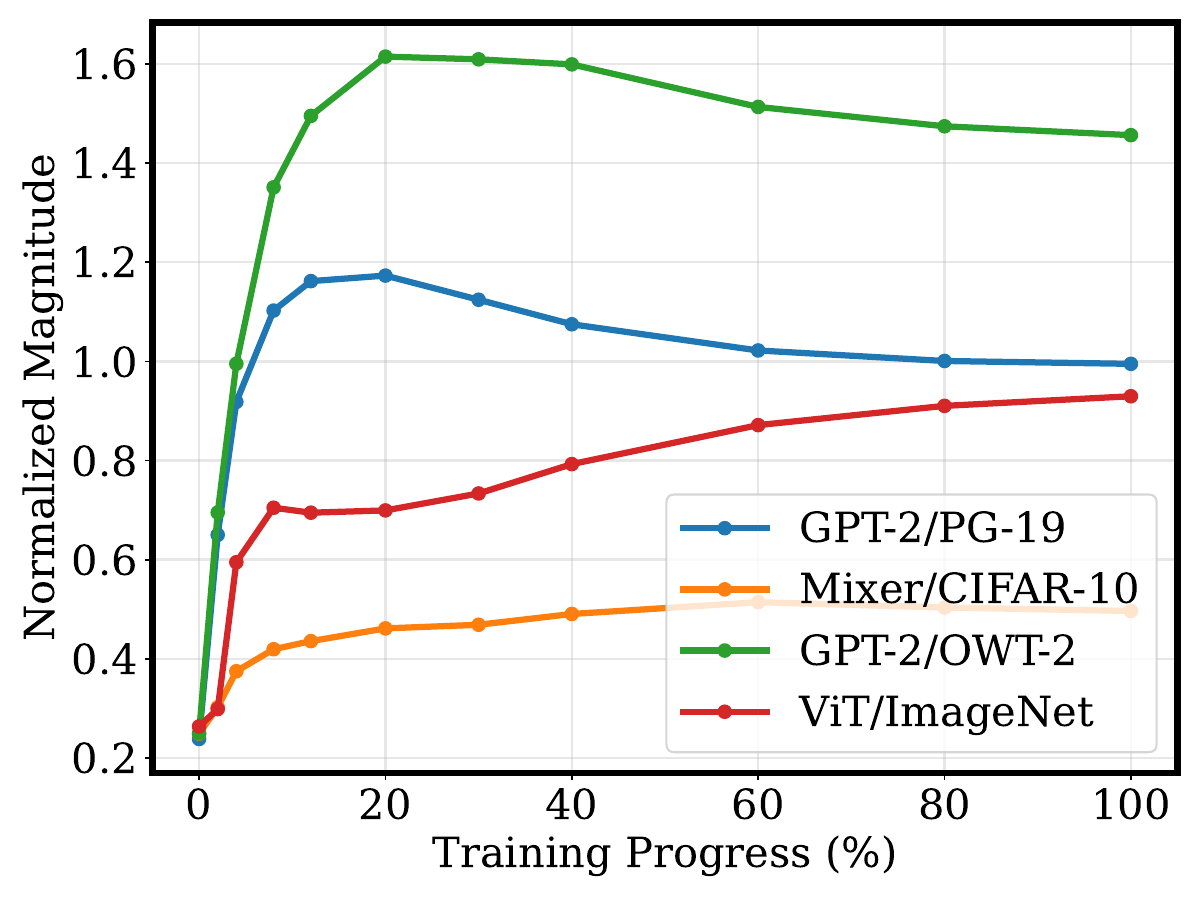}
        \caption{Evolution of total connectivity strength $\Gamma$.}
        \label{fig:total_strength_evol}
    \end{subfigure}
    \caption{\textbf{Evolution of the learned connectivity during training.}}
    \label{fig:both}
\end{figure}

\paragraph{Evolution of the connectivity during training.} We examine how residual weights evolve during training by tracking: (1) the \textbf{convergence distance} $\Delta_t \equiv \|\boldsymbol{\alpha}_T - \boldsymbol{\alpha}_t\|_2$, measuring how far current residual weights $\boldsymbol{\alpha}_t$ are from their final values $\boldsymbol{\alpha}_T$, and (2) total connectivity strength $\Gamma$ to capture connectivity dynamics. The evolution of $\Gamma$ (Fig.~\ref{fig:total_strength_evol}) reveals rapid growth during early training, followed by stabilization or slight decline around the 60\% mark. This pattern suggests that H-ACNs first undergo architectural exploration while learning the task, then shift to task-focused optimization once connectivity structure converges. The trajectory of $\Delta_t$ (Fig.~\ref{fig:avg_distance_from_final_values}) reveals similar dynamics.\footnote{Appendix~\ref{appendix:evol_cm} visualizes the evolution of the connectivity matrix $\mathbf{C}$, also detailing the emergence of the modularity shown in Fig.~\ref{fig:teaser}.}

\paragraph{Task difficulty.} To examine how task complexity affects connectivity patterns, we compute $\Gamma$ for networks trained on CIFAR-2, CIFAR-10, and ImageNet (1000 classes). Table~\ref{tab:res_mag} shows that $\Gamma$ increases with task difficulty, approaching the connectivity value of a vanilla residual network ($\Gamma = 1$) for the most complex tasks. However, unlike ResNets where connectivity is uniformly distributed (all $\alpha_i = 1$), H-ACNs dynamically allocate connectivity strength based on learned residual weights. Adaptive allocation allows H-ACNs to match or exceed ResNet performance on complex tasks, while maintaining the flexibility to compress on simpler tasks.

\paragraph{Connectivity patterns across modalities.} Our analysis reveals distinct connectivity patterns across modalities. Vision tasks (Figure~\ref{fig:teaser}) converge to connectivity matrices with stronger near-diagonal elements, suggesting a preference for connections between adjacent layers. Language tasks develop connectivity matrices with distinct block structures, indicating selective long-range connections between specific layer groups. These domain-specific adaptations demonstrate that H-ACNs learn connectivity patterns tailored to different computational requirements, rather than converging to a universal architecture.

\begin{wrapfigure}{r}{0.45\textwidth}
    \centering
    \vspace{-1.2em}
    \includegraphics[width=\linewidth]{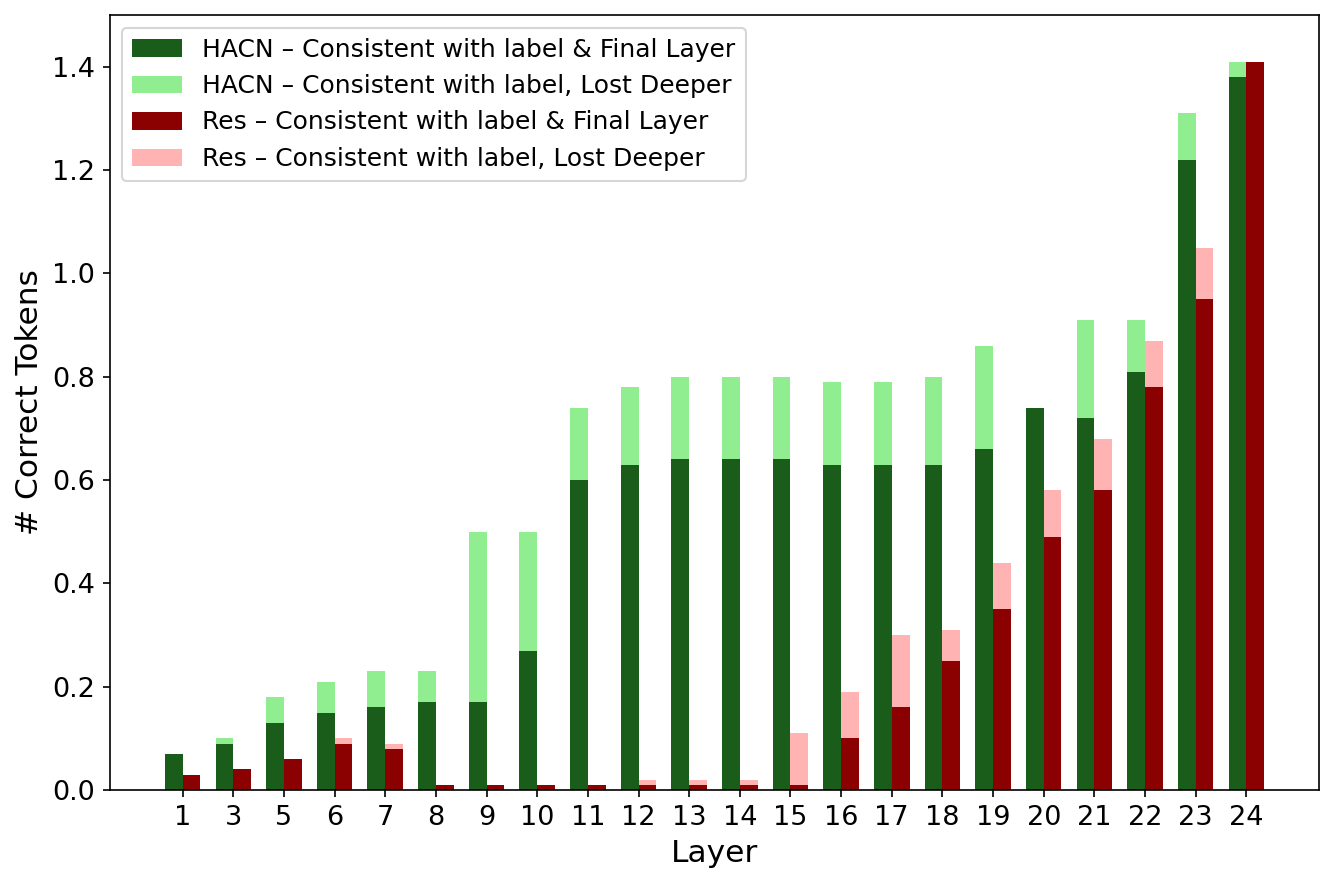}
    \caption{\textbf{GPT-2.} H-ACN vs.\ Res layer-wise performance on LAMBADA.}
    \label{fig:lambada}
    \vspace{-1em}
\end{wrapfigure}

\paragraph{Modularity, compression and performance.}
In Fig.~\ref{fig:lambada}, we show the layer-wise performance on LAMBADA for the GPT-2 H-ACN and ResNet models. Observe that for the H-ACN model the per-layer performance roughly corresponds to the three modules that appear in Fig.~\ref{fig:teaser}. Unlike ResNets, the middle layers of H-ACNs have surprisingly good performance on this long-range dependency task, suggesting that the middle H-ACN module has already built a useful discourse-level representation, functioning as a ``transcoder'' between the ``encoder'' module and the ``decoder'' module. This strong intermediate-layer performance also points to the \textbf{potential of H-ACNs for dynamic inference}: inputs could exit early at the end of the middle module (or earlier), cutting inference cost and latency while performance stays close to that of the full model~\citep{han2021dynamic}.

\paragraph{Cognitive analogies.}
These patterns exhibit intriguing parallels to brain organization: vision's local connectivity resembles the columnar organization of visual cortex~\citep{felleman1991distributed,riesenhuber1999hierarchical}, while language's modular blocks mirror the hierarchical structure of frontal-temporal language networks~\citep{friederici2011brain}. Moreover, the finding that task complexity increases connectivity strength aligns with brain studies showing that more demanding cognitive tasks recruit additional network connections and larger-scale integration across brain regions~\citep{bassett2010embedding}. This suggests H-ACNs may discover connectivity principles that reflect domain-appropriate information processing, consistent with the hierarchical modularity observed in brain networks~\citep{meunier2010modular}.

\paragraph{Computational analogies.} Our approach extends neural architecture search (NAS) by integrating auto-compressing inductive biases at initialization. We demonstrate that initializing H-ACNs closer to the ACN regime enables networks to learn connectivity patterns tailored to task complexity while maintaining training efficiency. This challenges the common practice of ResNet-like initialization in NAS and highlights the importance of architectural priors in shaping learned representations. Further comparisons with related work on learnable connectivity are provided in Appendix~\ref{appendix:related}.

\section{Conclusion}

We presented Hybrid Auto-Compressing Networks (H-ACNs), a unified architecture that interpolates between Auto-Compressing Networks and ResNets through trainable scalar residual weighting parameters, with ACNs and ResNets as special cases. H-ACNs achieve training efficiency comparable to ResNets while preserving the superior robustness, compression capabilities, and generalization of ACNs across vision transformers, MLP-mixers, and GPT-2 architectures. Learned residual weights exhibit modality- and task-specific connectivity patterns: vision tasks converge to local connectivity patterns, while language tasks develop modular hierarchical structures. Further, initialization near the ACN regime provides a crucial architectural prior that leads to better architectural choices. The emergence of domain-specific structures suggests that optimal architectural design should vary across modalities and tasks. This is a particularly promising direction for future work, namely, studying the functional connectivity patterns that emerge during training and working towards adaptive neural architecture design.

\section{Limitations \& Broader Impact}

Our evaluation focused on mid-scale experiments across a variety of tasks, models, and data modalities, providing initial evidence of the effectiveness and generality of our approach. However, scaling up the language modeling experiments to larger models and datasets is necessary to fully assess the robustness and applicability of our method in more demanding settings. Similarly, exploring modality-specific connectivity patterns in multimodal architectures could reveal additional insights into how adaptive connectivity can improve performance and efficiency across different types of data. While we explored various initialization schemes, the focus was primarily on auto-compressing versus residual initialization; a deeper study of more complex or structured initialization strategies remains as future work. Overall, our work aims to develop efficient and adaptive neural networks that adjust their computation and connectivity to the task, improving generalization and robustness.

\bibliographystyle{plainnat}
\bibliography{iclr2026_conference}

\begin{thebibliography}{44}
\providecommand{\natexlab}[1]{#1}
\providecommand{\url}[1]{\texttt{#1}}
\expandafter\ifx\csname urlstyle\endcsname\relax
  \providecommand{\doi}[1]{doi: #1}\else
  \providecommand{\doi}{doi: \begingroup \urlstyle{rm}\Url}\fi

\bibitem[Balduzzi et~al.(2017)Balduzzi, Frean, Leary, Lewis, Ma, and McWilliams]{balduzzi2017shattered}
David Balduzzi, Marcus Frean, Lennox Leary, JP~Lewis, Kurt Wan-Duo Ma, and Brian McWilliams.
\newblock The shattered gradients problem: If resnets are the answer, then what is the question?
\newblock In \emph{International conference on machine learning}, pages 342--350. PMLR, 2017.

\bibitem[Bassett et~al.(2010)Bassett, Greenfield, Meyer-Lindenberg, Weinberger, Moore, and Bullmore]{bassett2010embedding}
Danielle~S Bassett, Daniel~L Greenfield, Andreas Meyer-Lindenberg, Daniel~R Weinberger, Simon~W Moore, and Edward~T Bullmore.
\newblock Efficient physical embedding of topologically complex information processing networks in brains and computer circuits.
\newblock \emph{PLoS Computational Biology}, 6\penalty0 (4):\penalty0 e1000748, 2010.
\newblock \doi{10.1371/journal.pcbi.1000748}.

\bibitem[Bengio et~al.(1994)Bengio, Simard, and Frasconi]{279181}
Y.~Bengio, P.~Simard, and P.~Frasconi.
\newblock Learning long-term dependencies with gradient descent is difficult.
\newblock \emph{IEEE Transactions on Neural Networks}, 5\penalty0 (2):\penalty0 157--166, 1994.
\newblock \doi{10.1109/72.279181}.

\bibitem[Beyer et~al.(2022)Beyer, Zhai, and Kolesnikov]{beyer2022better}
Lucas Beyer, Xiaohua Zhai, and Alexander Kolesnikov.
\newblock Better plain vit baselines for imagenet-1k.
\newblock \emph{arXiv preprint arXiv:2205.01580}, 2022.

\bibitem[Bisk et~al.(2020)Bisk, Zellers, Gao, Choi, et~al.]{bisk2020piqa}
Yonatan Bisk, Rowan Zellers, Jianfeng Gao, Yejin Choi, et~al.
\newblock Piqa: Reasoning about physical commonsense in natural language.
\newblock In \emph{Proceedings of the AAAI conference on artificial intelligence}, volume~34, pages 7432--7439, 2020.

\bibitem[Cheng et~al.(2024)Cheng, Zhang, and Shi]{cheng2024survey}
Hongrong Cheng, Miao Zhang, and Javen~Qinfeng Shi.
\newblock A survey on deep neural network pruning: Taxonomy, comparison, analysis, and recommendations.
\newblock \emph{IEEE Transactions on Pattern Analysis and Machine Intelligence}, 2024.

\bibitem[Clark et~al.(2018)Clark, Cowhey, Etzioni, Khot, Sabharwal, Schoenick, and Tafjord]{clark2018think}
Peter Clark, Isaac Cowhey, Oren Etzioni, Tushar Khot, Ashish Sabharwal, Carissa Schoenick, and Oyvind Tafjord.
\newblock Think you have solved question answering? try arc, the ai2 reasoning challenge.
\newblock \emph{arXiv preprint arXiv:1803.05457}, 2018.

\bibitem[Csord{\'a}s et~al.(2025)Csord{\'a}s, Manning, and Potts]{csordas2025language}
R{\'o}bert Csord{\'a}s, Christopher~D Manning, and Christopher Potts.
\newblock Do language models use their depth efficiently?
\newblock \emph{arXiv preprint arXiv:2505.13898}, 2025.

\bibitem[Dorovatas et~al.(2025)Dorovatas, Paraskevopoulos, and Potamianos]{dorovatas2025auto}
Vaggelis Dorovatas, Georgios Paraskevopoulos, and Alexandros Potamianos.
\newblock Auto-compressing networks.
\newblock \emph{arXiv preprint arXiv:2506.09714}, 2025.

\bibitem[Dosovitskiy et~al.(2020)Dosovitskiy, Beyer, Kolesnikov, Weissenborn, Zhai, Unterthiner, Dehghani, Minderer, Heigold, Gelly, et~al.]{dosovitskiy2020image}
Alexey Dosovitskiy, Lucas Beyer, Alexander Kolesnikov, Dirk Weissenborn, Xiaohua Zhai, Thomas Unterthiner, Mostafa Dehghani, Matthias Minderer, Georg Heigold, Sylvain Gelly, et~al.
\newblock An image is worth 16x16 words: Transformers for image recognition at scale.
\newblock \emph{arXiv preprint arXiv:2010.11929}, 2020.

\bibitem[ElNokrashy et~al.(2022)ElNokrashy, AlKhamissi, and Diab]{elnokrashy2022depth}
Muhammad ElNokrashy, Badr AlKhamissi, and Mona Diab.
\newblock Depth-wise attention (dwatt): A layer fusion method for data-efficient classification.
\newblock \emph{arXiv preprint arXiv:2209.15168}, 2022.

\bibitem[Felleman and Van~Essen(1991)]{felleman1991distributed}
Daniel~J Felleman and David~C Van~Essen.
\newblock Distributed hierarchical processing in the primate cerebral cortex.
\newblock \emph{Cerebral Cortex}, 1\penalty0 (1):\penalty0 1--47, 1991.
\newblock \doi{10.1093/cercor/1.1.1-a}.

\bibitem[Frankle and Carbin(2018)]{frankle2018lottery}
Jonathan Frankle and Michael Carbin.
\newblock The lottery ticket hypothesis: Finding sparse, trainable neural networks.
\newblock \emph{arXiv preprint arXiv:1803.03635}, 2018.

\bibitem[Friederici(2011)]{friederici2011brain}
Angela~D Friederici.
\newblock The brain basis of language processing: from structure to function.
\newblock \emph{Physiological Reviews}, 91\penalty0 (4):\penalty0 1357--1392, 2011.
\newblock \doi{10.1152/physrev.00006.2011}.

\bibitem[Gao et~al.(2020)Gao, Biderman, Black, Golding, Hoppe, Foster, Phang, He, Thite, Nabeshima, et~al.]{gao2020pile}
Leo Gao, Stella Biderman, Sid Black, Laurence Golding, Travis Hoppe, Charles Foster, Jason Phang, Horace He, Anish Thite, Noa Nabeshima, et~al.
\newblock The pile: An 800gb dataset of diverse text for language modeling.
\newblock \emph{arXiv preprint arXiv:2101.00027}, 2020.

\bibitem[Han et~al.(2021)Han, Huang, Song, Yang, Wang, and Wang]{han2021dynamic}
Yizeng Han, Gao Huang, Shiji Song, Le~Yang, Honghui Wang, and Yulin Wang.
\newblock Dynamic neural networks: A survey.
\newblock \emph{IEEE transactions on pattern analysis and machine intelligence}, 44\penalty0 (11):\penalty0 7436--7456, 2021.

\bibitem[He et~al.(2016)He, Zhang, Ren, and Sun]{he2016deep}
Kaiming He, Xiangyu Zhang, Shaoqing Ren, and Jian Sun.
\newblock Deep residual learning for image recognition.
\newblock In \emph{Proceedings of the IEEE conference on computer vision and pattern recognition}, pages 770--778, 2016.

\bibitem[Huang et~al.(2017)Huang, Liu, Van Der~Maaten, and Weinberger]{huang2017densely}
Gao Huang, Zhuang Liu, Laurens Van Der~Maaten, and Kilian~Q Weinberger.
\newblock Densely connected convolutional networks.
\newblock In \emph{Proceedings of the IEEE Conference on Computer Vision and Pattern Recognition}, pages 4700--4708, 2017.

\bibitem[Konstantaropoulos et~al.(2025)Konstantaropoulos, Smirnakis, and Papadopouli]{konstantaropoulos2025neuro}
Orestis Konstantaropoulos, Stelios~Manolis Smirnakis, and Maria Papadopouli.
\newblock Neuro-inspired ensemble-to-ensemble communication primitives for sparse and efficient anns.
\newblock \emph{arXiv preprint arXiv:2508.14140}, 2025.

\bibitem[Krizhevsky(2009)]{Krizhevsky2009LearningML}
Alex Krizhevsky.
\newblock Learning multiple layers of features from tiny images.
\newblock 2009.
\newblock URL \url{https://api.semanticscholar.org/CorpusID:18268744}.

\bibitem[Lad et~al.(2025)Lad, Lee, Gurnee, and Tegmark]{lad2024remarkable}
Vedang Lad, Jin~Hwa Lee, Wes Gurnee, and Max Tegmark.
\newblock The remarkable robustness of {LLM}s: Stages of inference?
\newblock \emph{arXiv preprint arXiv:2406.19384}, 2025.

\bibitem[Larsson et~al.(2016)Larsson, Maire, and Shakhnarovich]{larsson2016fractalnet}
Gustav Larsson, Michael Maire, and Gregory Shakhnarovich.
\newblock Fractalnet: Ultra-deep neural networks without residuals.
\newblock \emph{arXiv preprint arXiv:1605.07648}, 2016.

\bibitem[Li et~al.(2018)Li, Xu, Taylor, Studer, and Goldstein]{li2018visualizing}
Hao Li, Zheng Xu, Gavin Taylor, Christoph Studer, and Tom Goldstein.
\newblock Visualizing the loss landscape of neural nets.
\newblock \emph{Advances in neural information processing systems}, 31, 2018.

\bibitem[Loshchilov and Hutter(2017)]{loshchilov2017decoupled}
Ilya Loshchilov and Frank Hutter.
\newblock Decoupled weight decay regularization.
\newblock \emph{arXiv preprint arXiv:1711.05101}, 2017.

\bibitem[Matsubara et~al.(2022)Matsubara, Levorato, and Restuccia]{matsubara2022split}
Yoshitomo Matsubara, Marco Levorato, and Francesco Restuccia.
\newblock Split computing and early exiting for deep learning applications: Survey and research challenges.
\newblock \emph{ACM Computing Surveys}, 55\penalty0 (5):\penalty0 1--30, 2022.

\bibitem[Meunier et~al.(2010)Meunier, Lambiotte, and Bullmore]{meunier2010modular}
David Meunier, Renaud Lambiotte, and Edward~T Bullmore.
\newblock Modular and hierarchically modular organization of brain networks.
\newblock \emph{Frontiers in Neuroscience}, 4:\penalty0 200, 2010.
\newblock \doi{10.3389/fnins.2010.00200}.

\bibitem[Pagliardini et~al.(2024)Pagliardini, Mohtashami, Fleuret, and Jaggi]{pagliardini2024denseformer}
Matteo Pagliardini, Amirkeivan Mohtashami, Francois Fleuret, and Martin Jaggi.
\newblock Denseformer: Enhancing information flow in transformers via depth weighted averaging.
\newblock \emph{arXiv preprint arXiv:2402.02622}, 2024.

\bibitem[Pham et~al.(2018)Pham, Guan, Zoph, Le, and Dean]{pham2018efficient}
Hieu Pham, Melody~Y. Guan, Barret Zoph, Quoc~V. Le, and Jeff Dean.
\newblock Efficient neural architecture search via parameter sharing.
\newblock In \emph{Proceedings of the 35th International Conference on Machine Learning}, volume~80, pages 4095--4104, 2018.

\bibitem[Radford et~al.()Radford, Wu, Child, Luan, Amodei, Sutskever, et~al.]{radford2019language}
Alec Radford, Jeffrey Wu, Rewon Child, David Luan, Dario Amodei, Ilya Sutskever, et~al.
\newblock Language models are unsupervised multitask learners.

\bibitem[Rae et~al.(2019)Rae, Potapenko, Jayakumar, and Lillicrap]{rae2019compressive}
Jack~W Rae, Anna Potapenko, Siddhant~M Jayakumar, and Timothy~P Lillicrap.
\newblock Compressive transformers for long-range sequence modelling.
\newblock \emph{arXiv preprint arXiv:1911.05507}, 2019.

\bibitem[Riesenhuber and Poggio(1999)]{riesenhuber1999hierarchical}
Maximilian Riesenhuber and Tomaso Poggio.
\newblock Hierarchical models of object recognition in cortex.
\newblock \emph{Nature Neuroscience}, 2\penalty0 (11):\penalty0 1019--1025, 1999.
\newblock \doi{10.1038/14819}.

\bibitem[Russakovsky et~al.(2014)Russakovsky, Deng, Su, Krause, Satheesh, Ma, Huang, Karpathy, Khosla, Bernstein, Berg, and Fei-Fei]{russakovsky2014imagenet}
Olga Russakovsky, Jia Deng, Hao Su, Jonathan Krause, Sanjeev Satheesh, Sean Ma, Zhiheng Huang, Andrej Karpathy, Aditya Khosla, Michael Bernstein, Alexander~C. Berg, and Li~Fei-Fei.
\newblock Imagenet large scale visual recognition challenge.
\newblock 2014.

\bibitem[Sanh et~al.(2020)Sanh, Wolf, and Rush]{sanh2020movement}
Victor Sanh, Thomas Wolf, and Alexander Rush.
\newblock Movement pruning: Adaptive sparsity by fine-tuning.
\newblock \emph{Advances in neural information processing systems}, 33:\penalty0 20378--20389, 2020.

\bibitem[Srivastava et~al.(2015)Srivastava, Greff, and Schmidhuber]{srivastava2015highway}
Rupesh~Kumar Srivastava, Klaus Greff, and J{\"u}rgen Schmidhuber.
\newblock Highway networks.
\newblock \emph{arXiv preprint arXiv:1505.00387}, 2015.

\bibitem[Su et~al.(2024)Su, Ahmed, Lu, Pan, Bo, and Liu]{su2024roformer}
Jianlin Su, Murtadha Ahmed, Yu~Lu, Shengfeng Pan, Wen Bo, and Yunfeng Liu.
\newblock Roformer: Enhanced transformer with rotary position embedding.
\newblock \emph{Neurocomputing}, 568:\penalty0 127063, 2024.

\bibitem[Tolstikhin et~al.(2021)Tolstikhin, Houlsby, Kolesnikov, Beyer, Zhai, Unterthiner, Yung, Steiner, Keysers, Uszkoreit, et~al.]{tolstikhin2021mlp}
Ilya~O Tolstikhin, Neil Houlsby, Alexander Kolesnikov, Lucas Beyer, Xiaohua Zhai, Thomas Unterthiner, Jessica Yung, Andreas Steiner, Daniel Keysers, Jakob Uszkoreit, et~al.
\newblock Mlp-mixer: An all-mlp architecture for vision.
\newblock \emph{Advances in neural information processing systems}, 34:\penalty0 24261--24272, 2021.

\bibitem[Vaswani et~al.(2017)Vaswani, Shazeer, Parmar, Uszkoreit, Jones, Gomez, Kaiser, and Polosukhin]{vaswani2017attention}
Ashish Vaswani, Noam Shazeer, Niki Parmar, Jakob Uszkoreit, Llion Jones, Aidan~N Gomez, {\L}ukasz Kaiser, and Illia Polosukhin.
\newblock Attention is all you need.
\newblock \emph{Advances in neural information processing systems}, 30, 2017.

\bibitem[Veit et~al.(2016)Veit, Wilber, and Belongie]{veit2016residual}
Andreas Veit, Michael~J Wilber, and Serge Belongie.
\newblock Residual networks behave like ensembles of relatively shallow networks.
\newblock \emph{Advances in neural information processing systems}, 29, 2016.

\bibitem[Wang et~al.(2023)Wang, Zhang, and Zhu]{wang2023drf}
Wei Wang, Yongxin Zhang, and Liang Zhu.
\newblock Drf-drc: dynamic receptive field and dense residual connections for model compression.
\newblock \emph{Cognitive Neurodynamics}, 17\penalty0 (6):\penalty0 1561--1573, 2023.

\bibitem[Yang et~al.(2020)Yang, Liu, Bao, and Shi]{yang2020interpolation}
Zonghan Yang, Yang Liu, Chenglong Bao, and Zuoqiang Shi.
\newblock Interpolation between residual and non-residual networks.
\newblock In \emph{International Conference on Machine Learning}, pages 10736--10745. PMLR, 2020.

\bibitem[Zaeemzadeh et~al.(2020)Zaeemzadeh, Rahnavard, and Shah]{zaeemzadeh2020norm}
Alireza Zaeemzadeh, Nazanin Rahnavard, and Mubarak Shah.
\newblock Norm-preservation: Why residual networks can become extremely deep?
\newblock \emph{IEEE transactions on pattern analysis and machine intelligence}, 43\penalty0 (11):\penalty0 3980--3990, 2020.

\bibitem[Zellers et~al.(2019)Zellers, Holtzman, Bisk, Farhadi, and Choi]{zellers2019hellaswag}
Rowan Zellers, Ari Holtzman, Yonatan Bisk, Ali Farhadi, and Yejin Choi.
\newblock Hellaswag: Can a machine really finish your sentence?
\newblock \emph{arXiv preprint arXiv:1905.07830}, 2019.

\bibitem[Zhang et~al.(2024)Zhang, Jiang, Gao, Willett, and Maire]{zhang2024residual}
Xiao Zhang, Ruoxi Jiang, William Gao, Rebecca Willett, and Michael Maire.
\newblock Residual connections harm generative representation learning.
\newblock \emph{arXiv preprint arXiv:2404.10947}, 2024.

\bibitem[Zhu et~al.(2024)Zhu, Huang, Huang, Zeng, Mao, Wu, Min, and Zhou]{zhu2024hyper}
Defa Zhu, Hongzhi Huang, Zihao Huang, Yutao Zeng, Yunyao Mao, Banggu Wu, Qiyang Min, and Xun Zhou.
\newblock Hyper-connections.
\newblock \emph{arXiv preprint arXiv:2409.19606}, 2024.

\end{thebibliography}

\clearpage
\appendix

\section{Training Details}
\label{appendix:training_details}

\paragraph{MLP-Mixer/CIFAR-10.} We use a 16-layer architecture with a hidden size $d=128$. The input image resolution is $32 \times 32$ with 3 channels and patches of size $4 \times 4$. The channel-mixing MLP dimension is set to $D_C = 512$, while the token-mixing dimension is $D_S = 64$. Training is performed with the AdamW optimizer~\citep{loshchilov2017decoupled}, using a maximum learning rate of $0.001$, a cosine learning rate scheduler with warmup, and a batch size of 64.

\paragraph{ViT/ImageNet.} We use the setup described by~\citet{beyer2022better}.

\paragraph{GPT-2.} We present our model and training hyperparameter choices in detail in Table~\ref{tab:pg19_model_training}.

\begin{table}[h]
\centering
\small
\begin{minipage}[t]{0.45\textwidth}
\centering
\begin{tabular}{ll}
\toprule
\textbf{Model hyperparam.} & \textbf{Value} \\
\midrule
Number of heads & 12 \\
Number of layers & 24 \\
Embedding size & 768 \\
Vocab size & 50304 \\
Sequence length & 256 \\
Dropout & 0.2 \\
Positional encoder & rotary \\
Tokenizer & GPT-2 \\
\midrule
Number of parameters & 208.54M \\
\bottomrule
\end{tabular}
\end{minipage}\hfill
\begin{minipage}[t]{0.45\textwidth}
\centering
\begin{tabular}{ll}
\toprule
\textbf{Training hyperparam.} & \textbf{Value} \\
\midrule
Batch size & 128 \\
Accumulation steps & 4 \\
Iterations & 240,000 \\
Learning rate & 0.001 \\
Warmup percent & 0.05 \\
Weight decay & 0.01 \\
$\beta_1$ & 0.9 \\
$\beta_2$ & 0.95 \\
Scheduler & cosine \\
Optimizer & AdamW \\
Gradient clipping & 1.0 \\
Data type & \texttt{torch.bfloat16} \\
Distributed backend & NCCL \\
\bottomrule
\end{tabular}
\end{minipage}
\caption{GPT-2 model configuration (left) and training configuration (right).}
\label{tab:pg19_model_training}
\end{table}

\section{Related Work}
\label{appendix:related}

\subsection{Multi-Path Architectures}

The development of multi-path architectures has been a critical advancement in addressing optimization challenges in deep neural networks, especially vanishing and exploding gradients \citep{279181}. Highway Networks \citep{srivastava2015highway} introduced gated skip connections that enabled effective training of very deep models by facilitating signal flow. Residual Networks (ResNets) \citep{he2016deep} simplified this design with identity skip connections, allowing deep models to be trained without introducing additional parameters. These architectures have been shown to improve gradient flow, smooth loss landscapes and enhance the gradient dynamics of deep networks~\citep{zaeemzadeh2020norm, li2018visualizing, balduzzi2017shattered}. Furthermore, ResNets have been interpreted as implicit ensembles of shallower networks, offering multiple computational paths of varying depth \citep{veit2016residual}. Building on the success of ResNets, a wide range of architectural variants have been proposed to increase representational capacity through richer feature fusion; DenseNets \citep{huang2017densely} replace addition-based fusion with concatenation to enable feature reuse across layers, while FractalNets \citep{larsson2016fractalnet} use recursive structures to create deep ensembles.

More recently, research has shifted towards \emph{learnable connectivity}, generalizing vanilla ResNets to architectures where inter-layer interactions are explicitly parameterized. Examples include learned weighted averaging across layer outputs \citep{pagliardini2024denseformer}, attention-based inter-layer fusion \citep{elnokrashy2022depth}, and hyper-connected modules \citep{zhu2024hyper}. These approaches can be formalized as:
\begin{equation}
\label{eq:input_general}
    \mathrm{input}_k = \sum_{i=0}^{k-1} \mathbf{c}_{i \to k} \, h_i,
\end{equation}
where $\mathbf{c}$ may be a learnable scalar, an input-dependent attention weight, or even a full matrix.

In this work, we restrict $\mathbf{c}$ to scalar parameters, keeping computation comparable to ResNets and ACNs while focusing on how these weights are initialized. Unlike DenseFormers, which require $O(L^2)$ residual parameters and $O(L)$ extra memory to cache all intermediate outputs, we introduce only $L$ learnable residual weights. These act jointly to produce each $\mathbf{c}$, yielding a far more parameter- and memory-efficient design.

\begin{figure}[h]
    \centering
    \includegraphics[width=0.65\linewidth]{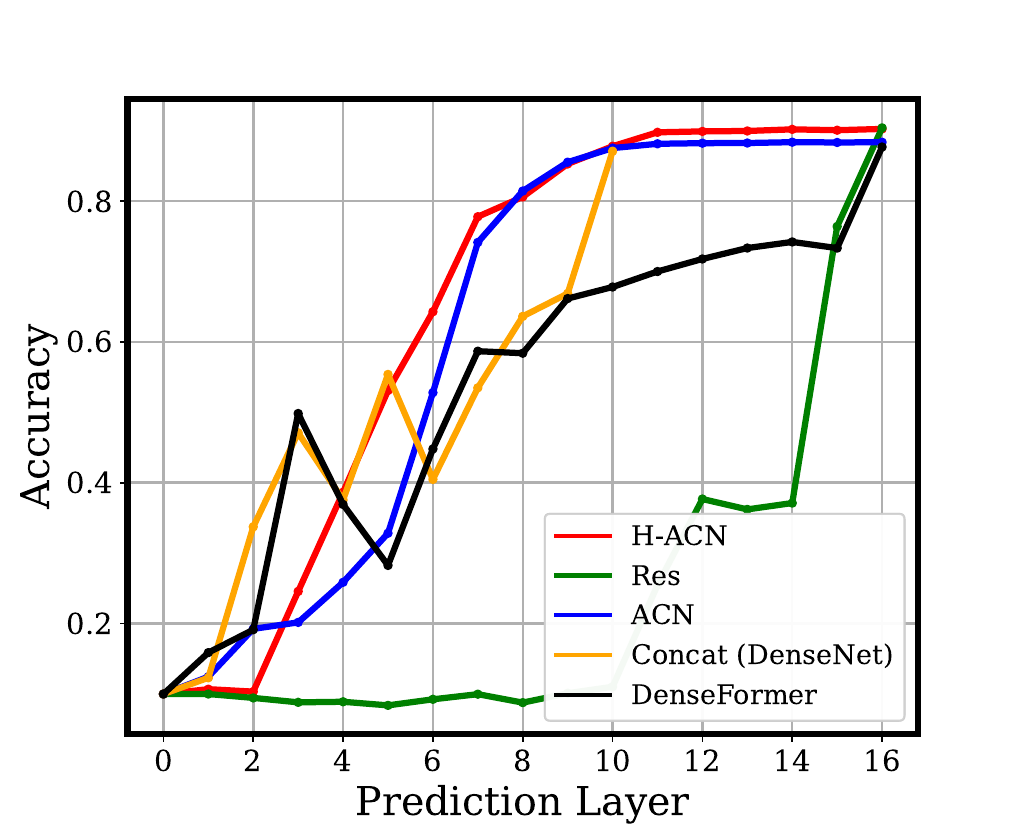}
    \caption{\textbf{MLP-Mixer/CIFAR-10.} We extend the experiment by including DenseFormer- and DenseNet-style Mixers.}
    \label{fig:appendix_c10}
\end{figure}

We show that leveraging the \emph{auto-compressing inductive bias} at initialization enables efficient learning of robust representations, with connectivity adapted to the task and modality. For comparison, we extend our MLP-Mixer/CIFAR-10 experiments with a DenseFormer-style mixer and a DenseNet (using concatenations instead of additions).\footnote{Because concatenations increase parameters per layer, we use a 10-layer DenseNet with a parameter count comparable to the 16-layer counterparts.} The results presented in Fig.~\ref{fig:appendix_c10} show that H-ACNs, initialized close to ACNs, achieve performance on par with vanilla ResNets at the same training speed, while surpassing all other architectures. This is achieved without additional memory overhead and with only 16 extra parameters. Moreover, H-ACNs display strong auto-compression, akin to ACNs, revealing redundancy in the predefined architecture.

\subsection{Pruning \& Dynamic Computation}

Another line of work includes \emph{pruning-based} methods~\citep{cheng2024survey, frankle2018lottery, sanh2020movement, konstantaropoulos2025neuro}, which remove redundant weights or connections to achieve architectural compression, and \emph{dynamic computation} methods~\citep{han2021dynamic, matsubara2022split}, which dynamically adjust computation based on the input. ACNs have already demonstrated that their auto-compression synergizes with these approaches, leading to stronger performance vs.\ inference-efficiency trade-offs compared to ResNets. H-ACNs follow the same principle: as we show in the main paper, intermediate layer performance is significantly better than ResNets and comparable to ACNs, suggesting that analogous advantages in efficiency and performance can be expected.

\section{Inter-Layer Connectivity Matrix of Standard Architectures}
\label{appendix:standard_cm}

\begin{figure}[h]
    \centering
    \begin{subfigure}[b]{0.32\textwidth}
        \centering
        \includegraphics[width=\textwidth]{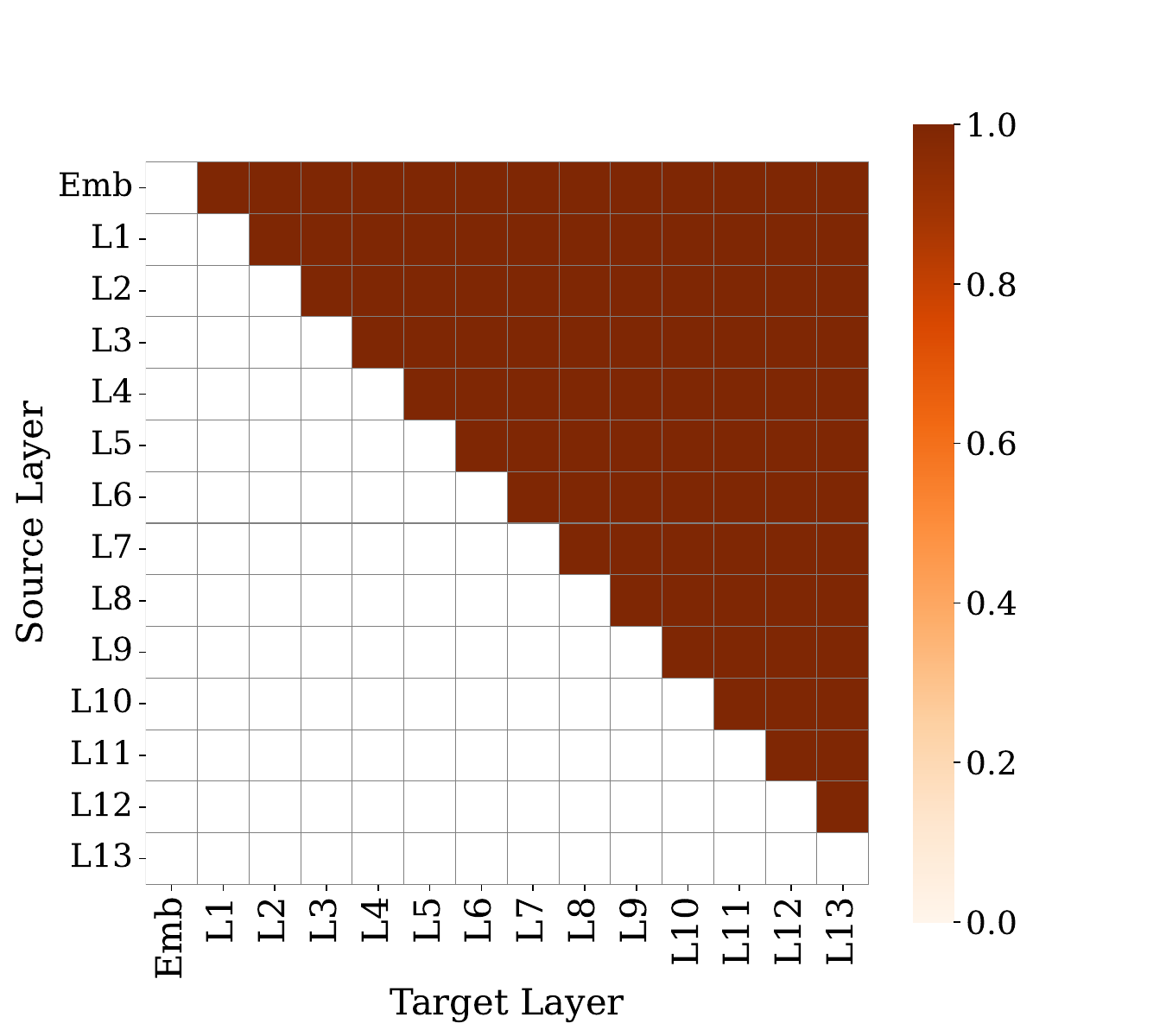}
        \caption{ResNet}
        \label{fig:res}
    \end{subfigure}\hfill
    \begin{subfigure}[b]{0.32\textwidth}
        \centering
        \includegraphics[width=\textwidth]{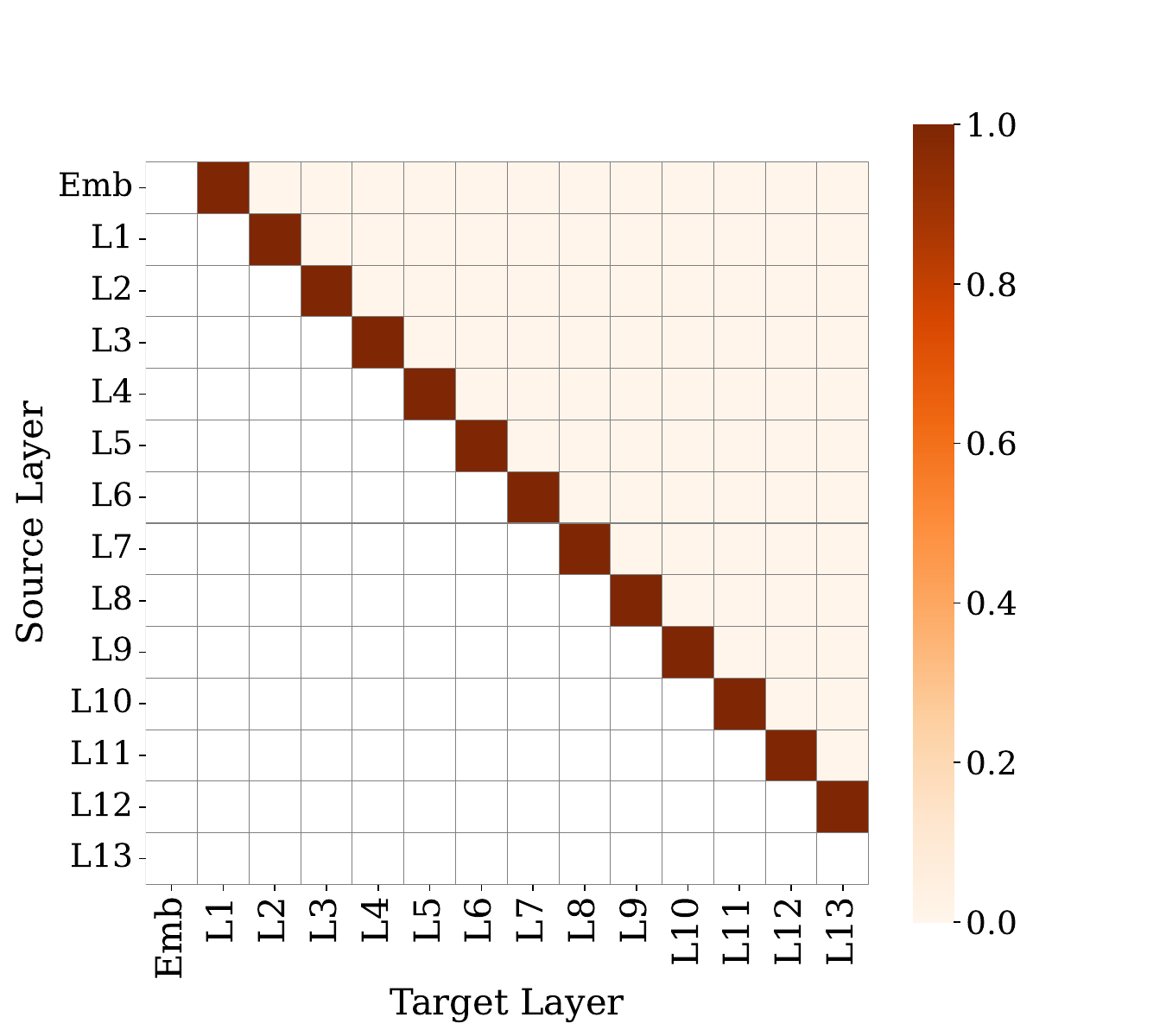}
        \caption{FFN}
        \label{fig:ffn}
    \end{subfigure}\hfill
    \begin{subfigure}[b]{0.32\textwidth}
        \centering
        \includegraphics[width=\textwidth]{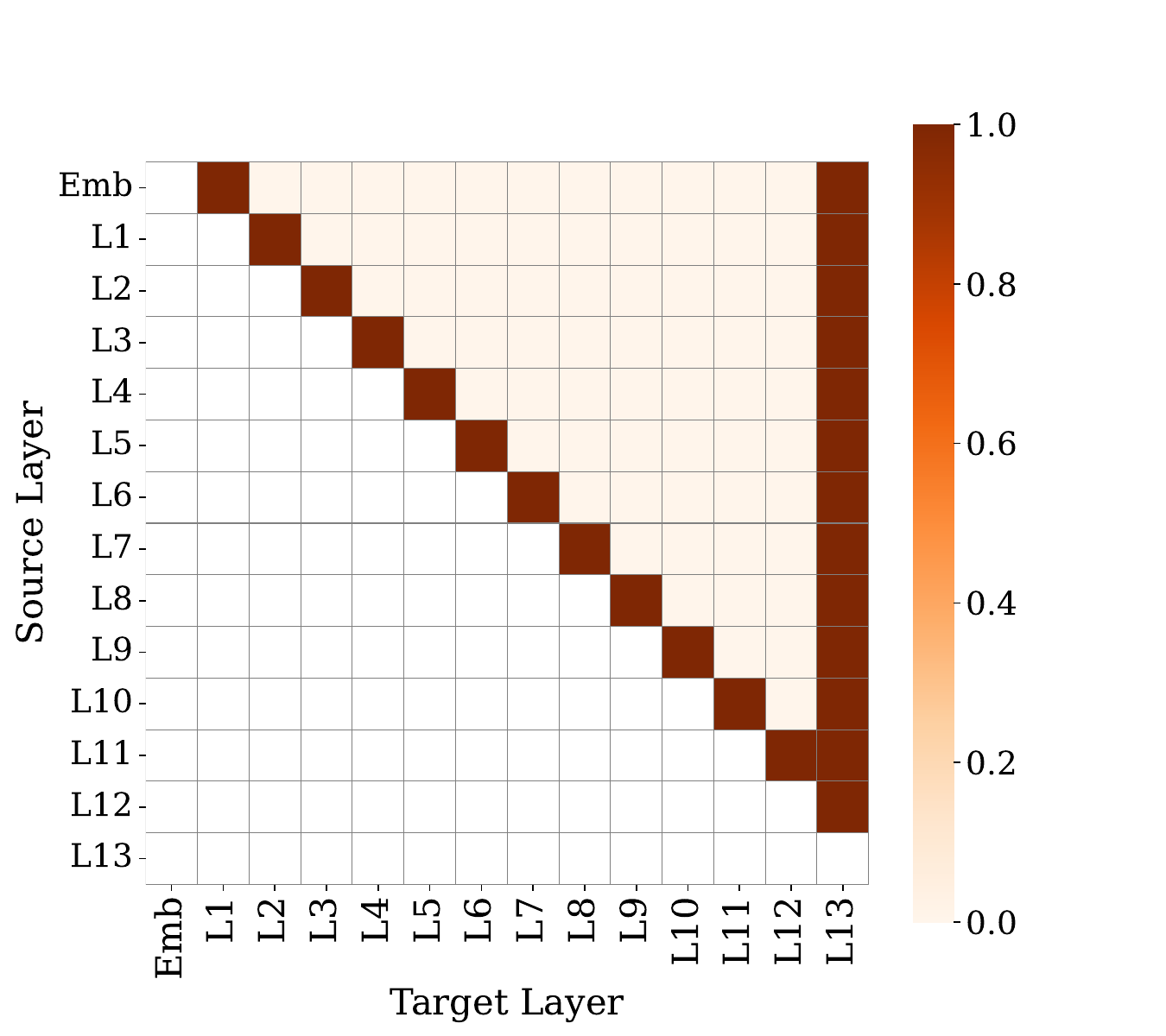}
        \caption{ACN}
        \label{fig:acn}
    \end{subfigure}
    \caption{Connectivity patterns across architectures.}
    \label{fig:standard_cm}
\end{figure}

Here, we show the \textbf{Direct Layer Connectivity Matrix}, as defined in the main paper, of FFNs, ResNets and ACNs. As explained, $C[i][j] = c_{i \to j}$ denotes the direct connection from source layer $i$ to target layer $j$. The matrices are shown in Fig.~\ref{fig:standard_cm}.

\section{Ablation Studies}
\label{appendix:ablation}

In this section, we further ablate the initialization of the $\alpha$ residual weights and provide a detailed explanation of the Depth-Adaptive LayerNorm (DepthLN) technique used in our experiments. Due to resource and time constraints, the ablation studies were performed on PG-19 with training on 6B tokens.

\paragraph{Initialization of alphas.} First, we ablate the choice of initialization for the residual weights. We vary the mean of the normal distribution used for initialization, as defined in the main paper, and also test alternative strategies: (1) \emph{Half layers}, using a normal with $\mu=0.4$ for the first half of the layers and $\mu=0.15$ for the rest; and (2) \emph{Exp.\ decay}, where the mean decays exponentially from $0.25$ to $0.1$ with increasing depth. We present the results in Table~\ref{tab:init_vs_ppl}.

\begin{table}[h]
\centering
\small
\setlength{\tabcolsep}{8pt}
\renewcommand{\arraystretch}{1.2}
\begin{tabular}{lc}
\toprule
\textbf{Initialization} & \textbf{PPL} \\
\midrule
$\mathcal{N}(0.15, 0.01)$ & 19.73 $\pm$ 0.15 \\
$\mathcal{N}(0.25, 0.01)$ & 19.25 $\pm$ 0.03 \\
$\mathcal{N}(0.15, 0.005)$ & 19.64 $\pm$ 0.04 \\
$\mathcal{N}(0.25, 0.005)$ & \textbf{19.22} $\pm$ 0.02 \\
Half layers: $\mathcal{N}(0.4, 0.005)/\mathcal{N}(0.15, 0.005)$ & 19.48 $\pm$ 0.05 \\
Exp.\ decay: $\mathcal{N}(0.25, 0.005) \rightarrow \mathcal{N}(0.1, 0.005)$ & 20.05 $\pm$ 0.04 \\
\bottomrule
\end{tabular}
\caption{Ablation of different residual weight initializations.}
\label{tab:init_vs_ppl}
\end{table}

Among all tested initializations, $\mathcal{N}(0.25, 0.005)$ achieves the best performance, despite being uniform across layers. Initialization strategies based on depth did not provide any improvement. As noted in the main paper, a more detailed exploration of initialization strategies is left for future work.

\paragraph{Depth-adaptive LayerNorm (DepthLN).} For a layer of dimension $d$ at depth $l$, let the standard LayerNorm of input $x_l \in \mathbb{R}^{d}$ be $\mathrm{LN}(x_l)$. Then, Depth-adaptive LayerNorm scales the normalized output by a learnable depth-dependent scalar $\alpha_l$:
\begin{equation}
\mathrm{DepthLN}(x_l) = \alpha_l \cdot \mathrm{LN}(x_l), \qquad
\alpha_l = 1 + l \cdot s,
\end{equation}
where $s$ is a small learnable strength factor initialized at $0.05$. This introduces only \emph{one extra parameter per layer}, enhancing forward signal flow without significant computational overhead. Ablation experiments (Table~\ref{tab:depthln_vs_ppl}) show that including DepthLN consistently improves H-ACN performance.

\begin{table}[h]
\centering
\small
\setlength{\tabcolsep}{8pt}
\renewcommand{\arraystretch}{1.2}
\begin{tabular}{lc}
\toprule
\textbf{Model} & \textbf{PPL} \\
\midrule
$\mathcal{N}(0.15, 0.01)$ & 19.73 $\pm$ 0.15 \\
↳ w/o DepthLN & 20.50 $\pm$ 0.20 \\
$\mathcal{N}(0.25, 0.01)$ & 19.25 $\pm$ 0.03 \\
↳ w/o DepthLN & 19.47 $\pm$ 0.08 \\
\bottomrule
\end{tabular}
\caption{Ablation of Depth-adaptive LayerNorm.}
\label{tab:depthln_vs_ppl}
\end{table}

\section{Evolution of the Direct Inter-Layer Connectivity Matrix}
\label{appendix:evol_cm}

\begin{figure}[h]
    \centering
    \includegraphics[width=\textwidth]{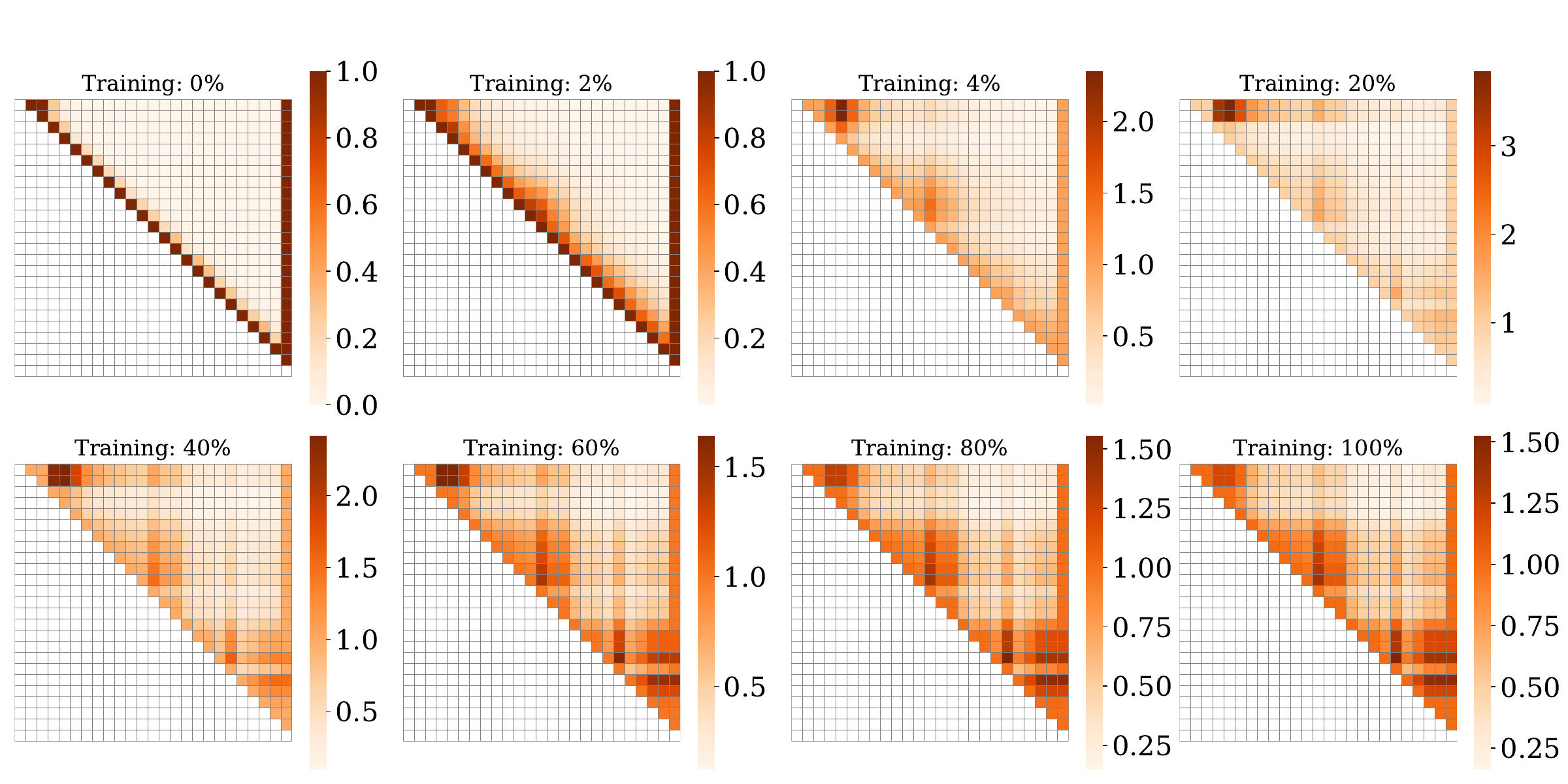}
    \caption{Evolution of the direct layer connectivity matrix during training of a GPT-2 decoder on PG-19.}
    \label{fig:cm_evol}
\end{figure}

In this section, we provide a detailed visualization of the evolution of the direct layer connectivity matrix $C$ during GPT-2 pre-training on PG-19. As shown in Fig.~\ref{fig:cm_evol}, we can observe (1) the sequential formation of modules during training, with the first two modules emerging initially, followed by the final one, and (2) that, consistent with the metrics reported in the main paper, the connectivity structure is largely established by 50--60\% of training, at which point the modules are clearly defined.

\section{Forward Pass of H-ACNs}
\label{appendix:algo}

Here, we present a pseudo-implementation of the forward pass of H-ACNs (Algorithm~\ref{algo:hybrid}), to further show the interpolation between ACNs and ResNets.

\begin{algorithm}[h]
\caption{Forward pass of ACNs \textbf{\textcolor{blue}{($a=0$)}} and ResNets \textbf{\textcolor{blue}{($a=1$)}}}
\label{algo:hybrid}
\begin{algorithmic}[1]
\State $x \gets \text{emb}(\mathit{input})$
\State $\mathit{current} \gets x$
\For{each $i$, \texttt{layer} in \textbf{enum}(\texttt{layers})}
    \State $x_{\text{out}} \gets \text{layer}(x)$
    \State $\mathit{current} \gets \mathit{current} + x_{\text{out}}$ \hfill {\textcolor{orange!70!black}{\# Long connections to the output are fixed}}
    \State $x \gets x_{\text{out}} + \textbf{\textcolor{blue}{a}}_i \cdot x$ \hfill {\textcolor{orange!70!black}{\# Short skip connections are weighted}}
\EndFor
\State $x_{\text{cls}} \gets \mathit{current}$
\State $x_{\text{cls}} \gets \text{cls}(x_{\text{cls}})$
\end{algorithmic}
\end{algorithm}

\section{Inter-Layer Connectivity vs.\ Layer Fusion}
\label{appendix:fusion}

Most previous works on learnable residual architectures (like DenseFormer~\citep{pagliardini2024denseformer} and Depth-Wise Attention~\citep{elnokrashy2022depth}) focus on \textbf{layer fusion}: how to weight or combine/fuse outputs from layers that are already fully connected. These methods preserve the classical ResNet assumption that every layer is directly connected to all subsequent layers, and the learnable parameters simply determine how these signals are fused (e.g., via weighted averaging, attention, or concatenation). Fusion mechanisms therefore operate \emph{within} an all-to-all connectivity pattern. In contrast, following ACNs, we focus on \textbf{inter-layer connectivity}: determining \emph{which layers should directly connect} in the first place. This represents a distinct and orthogonal architectural dimension compared to fusion, and both angles are crucial for network behavior. As evidenced by the FFN-to-ResNet and ResNet-to-ACN transitions, inter-layer connectivity structure fundamentally shapes information routing and gradient propagation.

\paragraph{ResNet-like initialization prevents exploration of connectivity.}
Importantly, existing learnable residual methods implicitly assume---and initialize close to---the classic ResNet regime, where all connections start equally active. Under such initializations, networks tend to remain ResNet-like throughout training. Below, we present key evidence supporting this claim:
\begin{itemize}
    \item Prior work, specifically Fig.~5 of \citet{pagliardini2024denseformer}, shows that learned connectivity remains nearly all-to-all, with additional increased weight on the input.
    \item In our unified formulation, initializing scalar connectivity weights to the residual regime ($\alpha = 1$ for all layers) leads to trained weights that stay extremely close to $1$, indicating that the model does not move away from the ResNet-like connectivity pattern. Specifically, the converged alphas are:
    \[
    \begin{bmatrix}
    0.99, 0.62, 1.00, 1.00, 0.95, 0.95, 0.98, 0.93, 0.94, 0.92, 0.94, 0.93 \\
    0.90, 0.90, 0.94, 0.95, 0.94, 0.95, 0.92, 0.94, 0.96, 1.00, 1.00, 1.00
    \end{bmatrix}
    \]
    \item We further verified this by training DenseFormer under our setup and observed the same behavior.
\end{itemize}

These findings challenge current practice: the field has largely optimized fusion mechanisms, but has not explored the space of inter-layer connectivity itself. ResNet-like initialization strongly biases the model toward the all-to-all regime, preventing it from discovering alternative connectivity structures that may lead to distinct learned representations (e.g., ACNs).

That said, we extend our experimental setup to systematically evaluate how different initialization strategies affect both the learned connectivity patterns and downstream performance under different layer-fusion mechanisms. The results in Table~\ref{tab:connectivity_init_ppl}\footnote{H-ACN w/o long is essentially the instantiation of various learnable residual works. LayerComb is a learnable architecture with $L^2$ parameters that combines the previous layer outputs \textbf{after the MLP} and not after the residual addition (full block) as in the case of DenseFormer.} indicate that ACN-like initialization, as proposed in this work, can lead to improved performance compared to the standard ResNet-style initialization. Notably, an $\mathcal{O}(L^2)$ learnable architecture---similar to DenseFormer---achieves the best perplexity when initialized with our ACN-like scheme. This provides key evidence that layer fusion and inter-layer connectivity (i.e., which layers connect to which) are orthogonal architectural dimensions.

\begin{table}[h]
\centering
\small
\setlength{\tabcolsep}{8pt}
\renewcommand{\arraystretch}{1.15}
\begin{tabular}{lc}
\toprule
\textbf{Init method} & \textbf{PPL} \\
\midrule
\multicolumn{2}{c}{\textbf{$\mathcal{O}(L)$ models}} \\
\midrule
H-ACN ($\mu=0.25$)             & 19.79 $\pm$ 0.015 \\
Res                            & 19.84 $\pm$ 0.01 \\
H-ACN ($\mu=0.5$)              & 19.97 $\pm$ 0.01 \\
H-ACN ($\mu=0.75$)             & 20.00 $\pm$ 0.01 \\
H-ACN ($\mu=1.0$)              & 19.93 $\pm$ 0.005 \\
H-ACN w/o long ($\mu=1.0$)     & 19.76 $\pm$ 0.01 \\
H-ACN w/o long ($\mu=0$)       & 19.80 $\pm$ 0.01 \\
\midrule
\multicolumn{2}{c}{\textbf{$\mathcal{O}(L^2)$ models}} \\
\midrule
DenseFormer                    & 19.74 $\pm$ 0.015 \\
LayerComb (Res-init)           & 19.63 $\pm$ 0.03 \\
LayerComb (ACN-init)           & \textbf{19.39} $\pm$ 0.02 \\
\bottomrule
\end{tabular}
\caption{Perplexity across initialization strategies for both linear- and quadratic-connectivity families.}
\label{tab:connectivity_init_ppl}
\end{table}

\section{Depth-Adaptive Transfer Learning}
\label{appendix:transfer}

A central claim of ACNs is their ability to dynamically allocate depth based on task difficulty: easier tasks naturally use fewer layers, emerging directly from the training dynamics. This leads to an important question: \textit{does this depth-adaptive behavior persist when ACNs are fused with ResNets under the H-ACN formulation?}

\begin{figure}[h]
    \centering
    \includegraphics[width=0.55\linewidth]{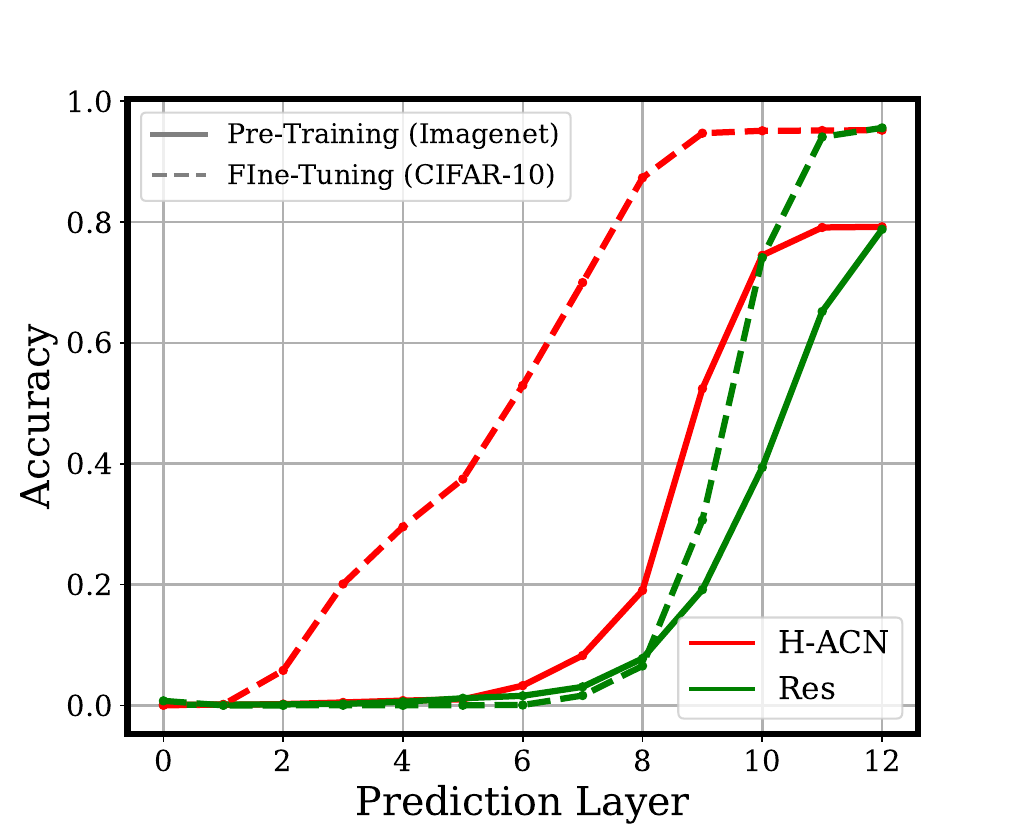}
    \caption{Depth allocation during fine-tuning from ImageNet to CIFAR-10. H-ACNs reduce reliance on upper layers for the simpler downstream task, enabling natural depth compression.}
    \label{fig:imagenet_to_c10}
\end{figure}

To examine this, we fine-tune our pretrained ImageNet ViT models on CIFAR-10. As shown in Fig.~\ref{fig:imagenet_to_c10}, H-ACNs continue to modulate their effective depth during downstream training. Specifically, the top three layers---important for ImageNet---become redundant for the simpler CIFAR-10 task and can be pruned with negligible impact on accuracy, reducing inference cost and latency.

This indicates that H-ACNs develop a more hierarchical organization of representations than standard residual architectures, enabling them to rely on fewer layers for simpler tasks. This opens a promising direction: large pretrained models may utilize full depth during large-scale pretraining, yet \emph{naturally adapt} their depth to downstream tasks without requiring external pruning procedures. Furthermore, such adaptive compression can support improved early-exit behavior, enabling additional latency gains, as already shown in the original ACN paper.

\end{document}